\pdfoutput=1
\documentclass[letterpaper]{article} %
\usepackage[preprint]{aaai2027}
\usepackage[hyphens]{url}  %
\usepackage{graphicx} %
\usepackage{natbib}  %
\usepackage{caption} %
\usepackage{algorithm}
\usepackage{algorithmic}
\usepackage{booktabs}
\usepackage{amsmath,amssymb}
\usepackage{amsthm}
\usepackage{siunitx}
\graphicspath{{figures/}}
\theoremstyle{definition}
\newtheorem{definition}{Definition}

\theoremstyle{plain}
\newtheorem{proposition}{Proposition}

\newcommand{\affilA}{Illinois Mathematics and Science Academy, Aurora, Illinois, USA}
\newcommand{\affilB}{University of Wisconsin--Madison, Madison, Wisconsin, USA}
\newcommand{\emailA}{mparashar@imsa.edu}
\newcommand{\emailB}{ambajaj@wisc.edu}

\newif\ifextended
\extendedtrue
\newcommand{\appx}[2]{\ifextended Appendix~\ref{#1}\else Appendix~#2 of the extended version\fi}
\newcommand{\tabx}[2]{\ifextended Table~\ref{#1}\else Table~#2 of the extended version\fi}
\newcommand{\figx}[2]{\ifextended Figure~\ref{#1}\else Figure~#2 of the extended version\fi}
\newcommand{\extcite}{\ifextended\else, \citealp{parashar2027extended}\fi}

\makeatletter
\newcommand{\val}[1]{\@ifundefined{val@#1}{\textbf{??\detokenize{#1}??}}{\csname val@#1\endcsname}}
\makeatother
\makeatletter
\@namedef{val@besthon_har}{94.8\%}
\@namedef{val@besthon_ndd4}{63.7\%}
\@namedef{val@besthon_pdb}{75.7\%}
\@namedef{val@besthon_voice}{80.1\%}
\@namedef{val@bestrec_har}{98.4\%}
\@namedef{val@bestrec_ndd4}{92.6\%}
\@namedef{val@bestrec_pdb}{99.3\%}
\@namedef{val@boot_ndd4_rf}{68.8\%}
\@namedef{val@boot_pdb_rf}{75.8\%}
\@namedef{val@bootci_ndd4_rf}{[57.8, 79.7]}
\@namedef{val@bootci_pdb_rf}{[69.1, 82.4]}
\@namedef{val@cnn_ndd4_gap}{27.6}
\@namedef{val@cnn_pdb_gap}{27.5}
\@namedef{val@cnn_pdb_subject}{71.7\%}
\@namedef{val@eeg_besthon}{73.9\%}
\@namedef{val@eeg_bestrec}{82.7\%}
\@namedef{val@eeg_idonly}{94.6\%}
\@namedef{val@eeg_maj}{61.7\%}
\@namedef{val@eeg_nsubj}{115}
\@namedef{val@eeg_nwin}{2875}
\@namedef{val@eeg_reid}{85.4\%}
\@namedef{val@eeg_reid_chance}{0.87\%}
\@namedef{val@em_corr_seg_ms}{71.3$\pm$2.7\%}
\@namedef{val@em_faith_seg_ms}{80.0$\pm$0.2\%}
\@namedef{val@em_nseg}{65,918}
\@namedef{val@em_rec_seg}{98.3\%}
\@namedef{val@em_sel_nseeds}{2}
\@namedef{val@em_sel_pts_ms}{8.7$\pm$2.6}
\@namedef{val@frug_all}{75.8\%}
\@namedef{val@frug_four}{75.7\%}
\@namedef{val@frug_one}{59.6\%}
\@namedef{val@frug_two}{65.0\%}
\@namedef{val@gap_ndd4_logreg}{17.2}
\@namedef{val@gap_ndd4_rf}{29.0}
\@namedef{val@gap_nddcd_logreg}{8.3}
\@namedef{val@har_gap_max}{5.6}
\@namedef{val@har_nsubj}{30}
\@namedef{val@har_nwin}{10,299}
\@namedef{val@idonly_har}{18.2\%}
\@namedef{val@idonly_ndd4}{96.1\%}
\@namedef{val@idonly_pdb}{99.3\%}
\@namedef{val@idonly_voice}{96.4\%}
\@namedef{val@idonlypost_ndd4}{96.3\%}
\@namedef{val@kappa_har}{0.20}
\@namedef{val@ks_ndd_corrkg}{0.98}
\@namedef{val@ks_ndd_gaphi}{30.7}
\@namedef{val@ks_ndd_gaplo}{1.0}
\@namedef{val@ks_ndd_kmax}{1.00}
\@namedef{val@ks_ndd_kmin}{0.25}
\@namedef{val@ks_ndd_mae}{2.3}
\@namedef{val@ks_ndd_npts}{33}
\@namedef{val@ks_ndd_rho}{0.934}
\@namedef{val@ks_ndd_rhosd}{0.002}
\@namedef{val@ks_pdb_corrkg}{0.99}
\@namedef{val@ks_pdb_gaphi}{22.4}
\@namedef{val@ks_pdb_gaplo}{2.0}
\@namedef{val@ks_pdb_mae}{0.3}
\@namedef{val@ks_pdb_rho}{0.991}
\@namedef{val@lam_har}{\ensuremath{-}0.035}
\@namedef{val@lam_ndd4}{+0.608}
\@namedef{val@lam_pdb}{+0.412}
\@namedef{val@maj_har}{18.9\%}
\@namedef{val@maj_ndd4}{32.6\%}
\@namedef{val@maj_pdb}{58.0\%}
\@namedef{val@maj_voice}{75.4\%}
\@namedef{val@mit_ndd4_pz_gap}{10.7}
\@namedef{val@ndd_rf_loso}{68.8\%}
\@namedef{val@ndd_rf_record}{92.6\%}
\@namedef{val@ndd_rf_subject}{63.7\%}
\@namedef{val@nfeat_ndd}{111}
\@namedef{val@nfeat_pdb}{169}
\@namedef{val@nsubj_ndd}{64}
\@namedef{val@nsubj_pdb}{165}
\@namedef{val@oracle_ls_holds}{all}
\@namedef{val@oracle_ls_maxdiff}{4.1}
\@namedef{val@oracle_nfolds}{28}
\@namedef{val@ov_ndd_reid_no}{86.8\%}
\@namedef{val@ov_ndd_retain}{65}
\@namedef{val@ov_pdb_reid_no}{98.9\%}
\@namedef{val@ov_pdb_retain}{95}
\@namedef{val@p_ndd4_rf}{3\times 10^{-6}}
\@namedef{val@p_nddcd_logreg}{0.055}
\@namedef{val@pdb_best_loso}{75.8\%}
\@namedef{val@pdb_best_record}{98.6\%}
\@namedef{val@perm_ndd4_re_p}{0.224}
\@namedef{val@perm_ndd4_un_p}{<0.005}
\@namedef{val@perm_pdb_obs}{98.5\%}
\@namedef{val@perm_pdb_re_null}{99.3\%}
\@namedef{val@perm_pdb_re_p}{1.000}
\@namedef{val@pnaive_nddcd_logreg}{1\times 10^{-5}}
\@namedef{val@rho_eegalc}{0.854}
\@namedef{val@rho_har}{0.896}
\@namedef{val@rho_voice}{0.856}
\@namedef{val@rhot_eegalc}{0.854}
\@namedef{val@rhot_har}{0.891}
\@namedef{val@rhot_ndd4}{0.933}
\@namedef{val@rhot_nddcd}{0.933}
\@namedef{val@rhot_pdb}{0.992}
\@namedef{val@rhot_voice}{0.856}
\@namedef{val@site_idonly}{58.0\%}
\@namedef{val@site_kappa}{0.580}
\@namedef{val@site_lam}{\ensuremath{-}0.001}
\@namedef{val@site_maj}{58.0\%}
\@namedef{val@site_nfolds_penalized}{2}
\@namedef{val@site_penalty}{5.5}
\@namedef{val@site_rho}{0.998}
\@namedef{val@site_worst}{Ga}
\@namedef{val@site_worst_penalty}{11.7}
\@namedef{val@voice_nsubj}{32}
\@namedef{val@voice_nwin}{195}
\makeatother
\makeatletter
\@namedef{val@cr_bci_eegalc}{[+0.15, +0.32]}
\@namedef{val@cr_bci_har}{[\ensuremath{-}0.05, \ensuremath{-}0.02]}
\@namedef{val@cr_bci_ndd4}{[+0.48, +0.66]}
\@namedef{val@cr_bci_nddcd}{[+0.09, +0.32]}
\@namedef{val@cr_bci_pdb}{[+0.34, +0.48]}
\@namedef{val@cr_bci_voice}{[\ensuremath{-}0.06, +0.28]}
\@namedef{val@cr_bp_eegalc}{1.00}
\@namedef{val@cr_bp_har}{0.00}
\@namedef{val@cr_bp_ndd4}{1.00}
\@namedef{val@cr_bp_nddcd}{1.00}
\@namedef{val@cr_bp_pdb}{1.00}
\@namedef{val@cr_bp_voice}{0.88}
\@namedef{val@cr_eeg122_io}{94.2\%}
\@namedef{val@cr_eeg122_lam}{+0.22}
\@namedef{val@cr_eeg122_ntr}{3050}
\@namedef{val@cr_eeg122_pnull}{75.6\%}
\@namedef{val@cr_eeg122_pobs}{80.9\%}
\@namedef{val@cr_eeg122_pp}{0.01}
\@namedef{val@cr_eeg122_rfrec}{81.8\%}
\@namedef{val@cr_eeg122_rfsub}{73.5\%}
\@namedef{val@cr_eeg122_rho}{0.849}
\@namedef{val@cr_em_file_acc_in}{95.0\%}
\@namedef{val@cr_em_file_acc_out}{77.6\%}
\@namedef{val@cr_em_file_foldmean}{88.4\%}
\@namedef{val@cr_em_file_seg}{88.3\%}
\@namedef{val@cr_em_file_segtab}{88.3}
\@namedef{val@cr_em_gain_pts}{8.3}
\@namedef{val@cr_em_gap_share}{44\%}
\@namedef{val@cr_em_id_nseeds}{3}
\@namedef{val@cr_em_io_all}{84.4\%}
\@namedef{val@cr_em_io_alltab}{84.4}
\@namedef{val@cr_em_io_in}{97.0\%}
\@namedef{val@cr_em_io_out}{64.3\%}
\@namedef{val@cr_em_io_range}{84.4 to 84.8\%}
\@namedef{val@cr_em_lam_in}{+0.11}
\@namedef{val@cr_em_maj_all}{69.6\%}
\@namedef{val@cr_em_maj_in}{82.1\%}
\@namedef{val@cr_em_never}{6}
\@namedef{val@cr_em_partial_accs}{79.8, 76.8, 83.5, 82.7\%}
\@namedef{val@cr_em_partial_nfolds}{4}
\@namedef{val@cr_em_reid_in}{93\%}
\@namedef{val@cr_em_reid_range}{93.0 to 94.0\%}
\@namedef{val@cr_em_share}{61\%}
\@namedef{val@cr_em_share_range}{61 to 62\%}
\@namedef{val@cr_icc_eeg}{0.28}
\@namedef{val@cr_icc_har}{0.04}
\@namedef{val@cr_icc_harwithin}{0.28}
\@namedef{val@cr_icc_site}{0.02}
\@namedef{val@cr_icc_voice}{0.75}
\@namedef{val@cr_iccl_har}{0.000}
\@namedef{val@cr_iccl_site}{0.005}
\@namedef{val@cr_lam_eegalc}{+0.24}
\@namedef{val@cr_lam_har}{\ensuremath{-}0.04}
\@namedef{val@cr_lam_ndd4}{+0.61}
\@namedef{val@cr_lam_nddcd}{+0.20}
\@namedef{val@cr_lam_pdb}{+0.41}
\@namedef{val@cr_lam_pdb_rfd3}{\ensuremath{-}0.02}
\@namedef{val@cr_lam_voice}{+0.10}
\@namedef{val@cr_nci_eegalc}{[+0.18, +0.35]}
\@namedef{val@cr_nci_voice}{[\ensuremath{-}0.06, +0.28]}
\@namedef{val@cr_perm_eegalc_obs}{83.1\%}
\@namedef{val@cr_perm_eegalc_re_null}{77.3\%}
\@namedef{val@cr_perm_eegalc_re_pfrac}{1/101}
\@namedef{val@cr_perm_voice3_obs}{88.7\%}
\@namedef{val@cr_perm_voice3_re_null}{85.0\%}
\@namedef{val@cr_perm_voice3_re_p}{0.13}
\@namedef{val@cr_perm_voice_obs}{91.8\%}
\@namedef{val@cr_perm_voice_re_null}{86.9\%}
\@namedef{val@cr_perm_voice_re_pfrac}{5/101}
\@namedef{val@cr_q_eegalc}{0.63}
\@namedef{val@cr_q_voice}{0.75}
\@namedef{val@cr_rho_eegalc_knn5}{0.494}
\@namedef{val@cr_rho_eegalc_lr1}{0.883}
\@namedef{val@cr_rho_voice_mlp}{0.051}
\@namedef{val@cr_train_voice_mlp}{0.07}
\@namedef{val@em_corr_seg_tab}{71.3$\pm$2.7}
\@namedef{val@em_faith_seg_tab}{80.0$\pm$0.2}
\@namedef{val@em_idonly_tab}{98.9}
\@namedef{val@em_rec_seg_tab}{98.3}
\makeatother

\title{Quantifying Identity Leakage in Repeated-Measurement\\
Machine Learning\ifextended\\ (Extended Version with Technical Appendix)\fi}
\author{Mihir Parashar\textsuperscript{\rm 1}, Aarya Bajaj\textsuperscript{\rm 2}}
\affiliations{
\textsuperscript{\rm 1}\affilA\\
\textsuperscript{\rm 2}\affilB
\ifextended\else\\
\emailA, \emailB
\fi
}

\begin{document}
\maketitle

\begin{abstract}
In repeated-measurement data, each subject contributes many trials or windows, so a
model evaluated with a record-wise split can score well by recognizing the subject
instead of solving the task. Subject-disjoint evaluation avoids this, but it cannot say
whether an existing record-wise result is evidence. We show that a record-wise protocol
admits a classifier of accuracy at least $\tilde\rho\kappa$, where $\tilde\rho$ is
subject re-identifiability and $\kappa$ is the share of records whose label equals their
subject's modal training label. Both factors are estimated from the data before the
target model is trained, and the classifier that attains the bound is identity
prediction followed by a training-label lookup. On two gait datasets, this
identity-only classifier reaches \val{idonly_pdb} and \val{idonly_ndd4} window-level
accuracy, matching or exceeding every model trained on the diagnosis, while the best
window-level subject-disjoint accuracies are \val{besthon_pdb} and \val{besthon_ndd4}. When
we vary $\kappa$ by relabeling gaitndd, a random forest's leakage gap tracks it
($r=\val{ks_ndd_corrkg}$), and on EEG, the audit predicted a large effect before any task
model was trained (identity-only accuracy \val{eeg_idonly}). On EEG, the restricted
permutation test passes a random forest whose record-wise score the audit flags, because
the two answer different questions. We also measure a model-selection channel that
subject-disjoint splitting does not close, and show that folds formed over walk files
rather than subjects account for part of a published gaitpdb result.
\end{abstract}

\begin{links}
\link{Code}{https://github.com/MihirParashar/gait-leakage-benchmark}
\ifextended\else
\link{Extended version}{https://github.com/MihirParashar/gait-leakage-benchmark/blob/main/leakage_extended.pdf}
\fi
\end{links}

\section{Introduction}
Leakage of test information into training is a common source of over-optimistic
results~\citep{kapoor2023}. Repeated-measurement data carry one leak by construction.
EEG, ECG and EMG recordings are cut into many windows per person, wearable and
human-activity recognition (HAR) studies collect long streams per participant, and
speech corpora hold many utterances per speaker. If such windows are split at random,
each person's windows land on both sides of the split, and a model can score well by
\emph{re-identifying the individual} and reading off the associated label. We call this
\textbf{identity leakage}. Throughout, the prediction target is a subject absent from
training; \S\ref{sec:audit} treats the case where the target is an enrolled subject's
future record.

The phenomenon is known. Patient-level splitting is standard in medical imaging, where
models key on scanner and patient artifacts~\citep{zech2018,oakdenrayner2020,roberts2021};
\citet{kaufman2012} formalized leakage, and \citet{kapoor2023} catalog it across
seventeen fields. \citet{saeb2017} showed that record-wise cross-validation (CV)
overestimates accuracy in wearable clinical prediction, while \citet{little2017}
attributed the effect to confounding and advised running both protocols and treating a
discrepancy as a warning. Neither says how large a discrepancy is diagnostic or which
datasets are exposed before a model is trained.

We supply a dataset-level quantity for this. Our contributions:
\begin{enumerate}\itemsep1pt
\item \textbf{A bound measurable before training} (\S\ref{sec:formal}). A record-wise
protocol admits a classifier of accuracy at least $\tilde\rho\kappa$ (Prop.~\ref{prop:gap});
when $\tilde\rho=\kappa=1$, a record-wise score cannot separate a model that learned the
task from one that memorized subjects (Prop.~\ref{prop:power}).
\item \textbf{The identity-only classifier} (\S\ref{sec:oracle}), which reaches
\val{idonly_pdb} on gaitpdb and \val{idonly_ndd4} on gaitndd without diagnostic training,
and a comparison with the permutation tests of \citet{chaibubneto2019}.
\item \textbf{Validation} (\S\ref{sec:kappa}): a controlled $\kappa$ sweep with two
controls that keep the task intact, an EEG dataset audited before any task model was
trained, a 10-probe sensitivity sweep, and subject-level bootstrap intervals.
\item \textbf{Limits of subject-disjoint splitting} (\S\ref{sec:elmaachi}): in the
released code of a published gaitpdb model, folds formed over walk files and checkpoint
selection on the reported fold.
\item \textbf{An audit} (Algorithm~\ref{alg:audit}) that needs only $(x,s,y)$, released
with the code.
\end{enumerate}
We do not allege that any published result is the product of leakage; for each paper we
report what it states about its split and what our measurements show.

\section{Related Work}\label{sec:related}
\paragraph{Record-wise evaluation and correlated data.} \citet{saeb2017} report the
record-wise protocol in roughly half the wearable studies they retrieved;
\citet{little2017} replied that subject-wise CV can underfit and that confounding, not
the split, is the culprit. \citet{rabinowicz2022cv} and \citet{yuval2025cv} derive
data-based corrections for the bias of a given model's CV estimate under correlated and
clustered data. Those corrections are model-specific. Our bound concerns one channel,
identity, and holds for every model the protocol admits.

\paragraph{Leakage.} \citet{kaufman2012} give a taxonomy; \citet{rosenblatt2024} rank
leakage types in connectome-based prediction and find, as we do in \S\ref{sec:elmaachi},
that some survive the standard fix; \citet{varoquaux2018} and \citet{poldrack2020}
stress the wide error bars of small samples.

\paragraph{Identity confounding.} \citet{chaibubneto2019} detect identity confounding in
digital health with permutation tests on a trained model, returning a $p$-value for that
model's score. $\tilde\rho$ and $\kappa$ need only $(x,s,y)$, so they are available
before the target model is trained and bound what the protocol offers every model. The
two answer different questions and can disagree: on EEG, the restricted test passes a
random forest whose record-wise score our audit flags (\S\ref{sec:oracle}).

\paragraph{Variance components.} $\tilde\rho$ and $\kappa$ are related to classical
repeated-measures quantities. Under a Gaussian random-intercept model with between- and
within-subject covariances $\Sigma_b$ and $\Sigma_w$, the accuracy of the Bayes subject
classifier depends on them only through the eigenvalues of $\Sigma_w^{-1}\Sigma_b$, a
multivariate intraclass correlation (ICC); $\kappa$ is the label-side analogue
($\kappa=1$ exactly when the label has no within-subject variance; the label ICC is 1.00
on our $\kappa=1$ tasks and \val{cr_iccl_har} on HAR). $\tilde\rho$ needs no model of
the data, pools all features, and is in accuracy units, so $\tilde\rho\kappa$ is
comparable to a reported accuracy and a constructed classifier attains it. Per-feature
ICC does not capture this: the median ICC(1) by subject is \val{cr_icc_eeg} on EEG and
\val{cr_icc_voice} on voice, yet a single probe re-identifies subjects at
\val{rho_eegalc} and \val{rho_voice} on these datasets (\appx{app:icc}{P}\extcite). Mixed models
estimate effects within a specified model; they do not bound a black-box classifier's CV
score.

\paragraph{Shortcuts and gait.} Identity leakage is a
shortcut~\citep{geirhos2020shortcut} created by the split. People are recognizable from
gait~\citep{nixon2006,connor2018gaitbiometric}, EEG, ECG and speech, which is what exposes
these modalities. Gait degrades in Huntington's disease (HD), ALS and Parkinson's disease
(PD)~\citep{hausdorff1997,hausdorff2000,yogev2005,hausdorff2007,frenkeltoledo2005}, and
reported accuracies are high~\citep{ndd_survey2024,nguyen2020entropy,erdas2024qr};
\citet{choi2026subjectwise} argue qualitatively that record-wise segmentation of
gaitpdb leaks.

\section{Problem Formalization}\label{sec:formal}
A repeated-measurement dataset is $\mathcal{D}=\{(x_i, y_i, s_i)\}_{i=1}^{N}$ with
observation $x_i$, label $y_i\in\mathcal{Y}$ and subject $s_i\in\mathcal{S}$, where
$N \gg |\mathcal{S}|$. When labels are subject-level we write $\ell(s)$ for subject
$s$'s label, so $y_i=\ell(s_i)$. A protocol partitions indices into folds
$(\mathcal{I}^{\text{tr}}, \mathcal{I}^{\text{te}})$; it is \emph{subject-disjoint} if
no subject has records in both. Record-wise CV is not subject-disjoint; subject-wise
grouped CV and leave-one-subject-out (LOSO) are. $\pi_{\max}$ is the majority-class rate.

\begin{definition}[Identity leakage]
For a learning algorithm with output $\hat f$ and a score $R$ for which larger is better
(accuracy here), the \emph{leakage gap} is
$\Delta_{\!f} = \mathbb{E}[R(\hat f)\mid \text{record-wise}]
       - \mathbb{E}[R(\hat f)\mid \text{subject-disjoint}]$ on the same data, features
and model; identity leakage is present when $\Delta_{\!f}>0$.
\end{definition}

\noindent We do not use $\sup_f \Delta_{\!f}$, which is degenerate (an adversarial
algorithm can be perfect record-wise and at chance subject-disjoint); the propositions
bound what a record-wise protocol \emph{admits}.

\begin{definition}[Within-class identifiability]
$\rho_c$ is the closed-set re-identification accuracy among subjects with $\ell(s)=c$,
under an observation-level split; chance is $1/|\{s:\ell(s)=c\}|$.
\end{definition}

\begin{definition}[Identity-label determinacy]
Let $m(s)$ be the most frequent label of subject $s$ in the training fold. Then
$\kappa=\Pr[\,y_i = m(s_i)\,]$ over test records. Subject-level labels give $\kappa=1$.
\end{definition}

\begin{definition}[Conditional re-identifiability]
A \emph{probe} $\hat s$ is a classifier trained on the training fold to predict $s$
from $x$, over all subjects. $\tilde\rho(\hat s)=\Pr[\,\hat s(x_i)=s_i \mid
y_i=m(s_i)\,]$, its accuracy on test records that carry their subject's modal label.
When $\kappa=1$, $\tilde\rho$ is the plain re-identification accuracy $\rho$.
\end{definition}

\begin{proposition}[The identity channel guarantees accuracy $\tilde\rho\kappa$]\label{prop:gap}
Assume every test subject has at least one training record (true for record-wise
$k$-fold CV whenever a subject's records fall in at least two folds). Then the
classifier $x\mapsto m(\hat s(x))$ has expected accuracy at least $\tilde\rho(\hat s)\kappa$.
Without the assumption, the bound holds with $\tilde\rho$ and $\kappa$ computed on test
records whose subject is in training, multiplied by $\Pr[s_i\in\text{train}]$.
\end{proposition}

\begin{proof}
Let $B=\{y_i=m(s_i)\}$ and $C=\{\hat s(x_i)=s_i\}$. On $B\cap C$ the output
$m(\hat s(x_i))=m(s_i)=y_i$ is correct, so accuracy $\ge\Pr[B\cap C]=\Pr[B]\Pr[C\mid
B]=\kappa\tilde\rho$.
\end{proof}

\noindent Proposition~\ref{prop:gap} is a short argument, and we do not present it as a
theoretical contribution. Its use is that both factors are measured from $(x,s,y)$ before the target
model is trained, so the accuracy a leaky protocol makes available is a property of the
dataset. The bound holds for any probe; a weak probe only loosens it. Where
$\tilde\rho\approx1$, it is attained (within \val{ks_pdb_mae} to \val{ks_ndd_mae} points on
gait, \S\ref{sec:kappa}). Elsewhere the classifier exceeds it by a measurable amount: at
$\kappa=1$, its accuracy is exactly $\rho+(1-\rho)q$, where $q$ is the rate at which a
misidentified record still receives its own label ($q=\val{cr_q_eegalc}$ on EEG,
\val{cr_q_voice} on voice, close to the majority rate).

\begin{proposition}[Record-wise accuracy cannot discriminate when $\rho=\kappa=1$]\label{prop:power}
Let $\rho=1$ and $y=\ell(s)$, and contrast two regimes: (A) \emph{no task information},
$\ell$ is drawn independently of the subjects' observation laws $P_{x\mid s}$; (B)
\emph{task information}, $\ell(s)=\varphi(P_{x\mid s})$ for a functional $\varphi$ shared
by all subjects, and $P_{x\mid s}$ is identifiable from a subject's records (for example,
i.i.d.\ records and $n_s$ large enough to determine $P_{x\mid s}$). Record-wise Bayes
accuracy is $1$ under both. Under (A), any algorithm trained on subjects other than
$s^\star$ has expected accuracy at most $\pi_{\max}$ on $s^\star$; under (B) a
subject-disjoint predictor can attain $1$.
\end{proposition}

\noindent A record-wise score is therefore identical in the two regimes: when
$\rho,\kappa\approx1$, it carries no evidence about the task. The proof is in
\appx{app:proof}{A}. Identity leakage is one of several
channels (session, temporal, preprocessing, selection; \appx{app:taxonomy}{C}); we fit
all transforms inside the training fold.

\section{The Leakage Audit}\label{sec:audit}
\begin{algorithm}[t]
\caption{Identity-leakage audit}
\label{alg:audit}
\textbf{Input}: records $(x_i,s_i,y_i)$; record-wise folds; probe family $\mathcal{F}$\\
\textbf{Output}: $\tilde\rho$, $\kappa$, $\Lambda$, verdict
\begin{algorithmic}[1]
\FOR{each fold $(\mathcal{I}^{\text{tr}},\mathcal{I}^{\text{te}})$}
\STATE $m(s)\leftarrow$ most frequent label of $s$ in $\mathcal{I}^{\text{tr}}$
\STATE $\kappa\leftarrow$ share of $i\in\mathcal{I}^{\text{te}}$ with $y_i=m(s_i)$
\FOR{each probe family member $\hat s\in\mathcal{F}$}
\STATE train $\hat s$ on $\{(x_i,s_i): i\in\mathcal{I}^{\text{tr}}\}$
\STATE $\tilde\rho(\hat s)\leftarrow$ accuracy of $\hat s$ on $\{i\in\mathcal{I}^{\text{te}}: y_i=m(s_i)\}$
\STATE identity-only prediction: $\hat y_i\leftarrow m(\hat s(x_i))$
\ENDFOR
\ENDFOR
\STATE average over folds; $\pi_{\max}\leftarrow$ majority-class rate
\STATE $\Lambda\leftarrow\tilde\rho\kappa-\pi_{\max}$ with $\tilde\rho=\max_{\hat s}\tilde\rho(\hat s)$
\STATE resample subjects $B$ times; recompute $\tilde\rho$ (max taken inside each resample), $\kappa$, $\pi_{\max}$, $\Lambda$
\STATE \textbf{return} \textsc{stop} if the 95\% interval of $\Lambda$ lies above $0$, else \textsc{inconclusive}
\end{algorithmic}
\end{algorithm}

Algorithm~\ref{alg:audit} turns the formalization into a report produced before any
accuracy number is trusted. It uses observations, subject identifiers and training
labels only; it trains auxiliary probes but never the target model. The identity-only
classifier is identity prediction followed by a training-label lookup.

\paragraph{Decision.} By Prop.~\ref{prop:gap}, the identity channel alone guarantees
$\tilde\rho\kappa$. The \emph{leakage capacity} $\Lambda=\tilde\rho\kappa-\pi_{\max}$ is
the accuracy above the majority baseline reachable with no task information. If
$\Lambda>0$, the benchmark can be won without learning the task, and record-wise numbers
on it are not evidence about the task. The boundary is derived, so no threshold is tuned.
Because the verdict reads a sign, we report subject-level bootstrap intervals and read
the sign only when the interval excludes $0$. A probe can only understate $\tilde\rho$,
so the audit takes the best member of a declared family, with the choice nested inside
the bootstrap. Optional class-wise probes ($\rho_c$, trained within each class) feed only
a scalar summary, the Identity-Leakage Index (ILI), the chance-normalized minimum of the
$\rho_c$; no result depends on it.

\paragraph{One-sided interpretation.} $\Lambda>0$ is sufficient for record-wise accuracy
to be uninformative; $\Lambda\le0$ certifies nothing, since a model can combine residual
identity with task information. UCI-HAR has $\Lambda=\val{lam_har}$ yet a
\val{har_gap_max}-point gap, and per-subject $z$-scoring drives gaitndd to $\Lambda<0$
while a \val{mit_ndd4_pz_gap}-point gap survives (\S\ref{sec:robust}). Subject-disjoint
evaluation stays the default either way. $\Lambda$ also does not predict one model's
gap: at fixed $\Lambda$ on gaitndd, $\Delta_f$ ranges from \val{gap_ndd4_logreg} to
\val{gap_ndd4_rf} points across models (\tabx{tab:leakage}{A1}). It bounds what the
protocol admits.

\paragraph{Longitudinal targets.} When the target is an enrolled subject's future record,
as in longitudinal monitoring, sharing subjects across the split is legitimate and
record-wise or forward-chaining evaluation is the right protocol. The identity-only
classifier then becomes the carry-forward baseline (accuracy at least
$\tilde\rho\kappa$) that any within-subject forecaster must beat.

\section{Experimental Setup}\label{sec:setup}

\begin{figure*}[t]
\centering
\includegraphics[width=\linewidth]{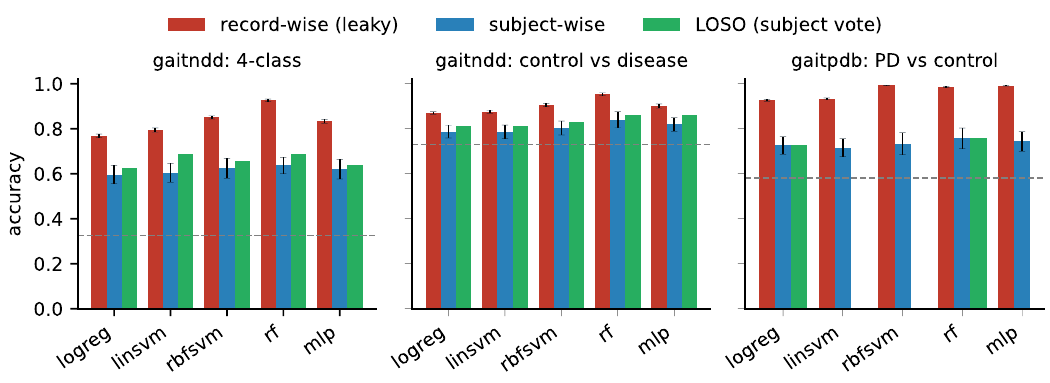}
\caption{Accuracy under record-wise, subject-wise, and LOSO protocols, by model and task.
Error bars are 95\% intervals across folds and repeats; the dashed line is the
majority-class baseline. The record-wise minus subject-wise difference is the leakage
gap. On gaitpdb, LOSO was run for logistic regression and RF only.}
\label{fig:gap}
\end{figure*}

\paragraph{Datasets.} We use open datasets that span the range of $\kappa$.
\textbf{gaitndd}~\citep{goldberger2000,hausdorff2000}: stride-interval series from
\val{nsubj_ndd} subjects (16 control, 15 PD, 20 HD, 13 ALS), 20-stride windows.
\textbf{gaitpdb}~\citep{yogev2005,hausdorff2007,frenkeltoledo2005}: 18-channel vertical
ground-reaction force at \SI{100}{\hertz} from \val{nsubj_pdb} subjects (72 control,
93 PD), \SI{5}{\second} windows. \textbf{PD voice}~\citep{little2007voice}:
\val{voice_nwin} recordings from \val{voice_nsubj} speakers. \textbf{UCI-HAR}~\citep{anguita2013har}:
\val{har_nwin} inertial windows from \val{har_nsubj} subjects. \textbf{UCI EEG}~\citep{begleiter1999eeg}:
\val{eeg_nwin} one-second 64-channel trials from \val{eeg_nsubj} subjects. Windows overlap
50\%. All but HAR have $\kappa=1$; HAR is the negative control. gaitndd supports a
four-class and a control-vs-disease task, giving six tasks (preprocessing and features:
\appx{app:methods}{D}).

\paragraph{Models and protocols.} Logistic regression, linear and RBF SVMs, random forest
(RF) and an MLP~\citep{pedregosa2011}, plus a 1D-CNN on the raw signal and a
reimplementation of a published architecture. Scaling is fit inside each training fold.
Protocols differ only in the split: record-wise (stratified $k$-fold ignoring subject),
subject-wise (stratified group $k$-fold) and LOSO. Subject-level numbers aggregate window
predictions by majority vote. We test gaps with the corrected resampled $t$-test of
\citet{nadeau2003inference}. Every number in the text is generated from the released
result files. All experiments except the two neural ones run on a CPU.

\section{Results}

\begin{figure}[tb]
\centering
\includegraphics[width=\linewidth]{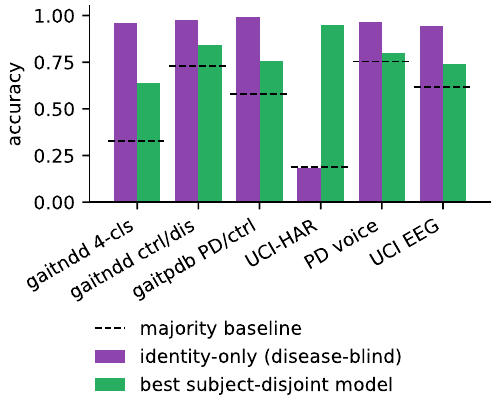}
\caption{The identity-only classifier, which never trains on the diagnosis, against the
best subject-disjoint model and the majority baseline (window-level). Where $\kappa=1$, it
matches or exceeds a model trained on the diagnosis; on UCI-HAR it falls to the baseline.}
\label{fig:idonly}
\end{figure}

\begin{figure}[tb]
\centering
\includegraphics[width=\linewidth]{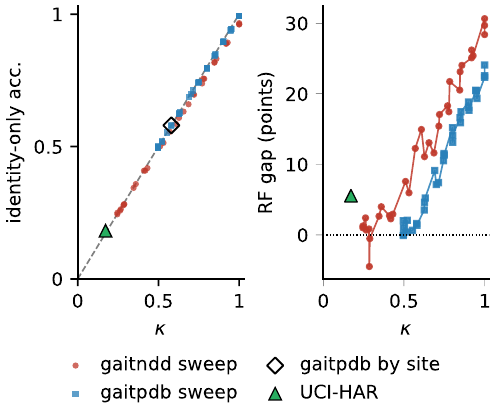}
\caption{The $\kappa$ sweep with the two task-intact controls beside it. \textbf{Left:}
identity-only accuracy against $\kappa$ for the relabeling sweeps (features unchanged),
gaitpdb grouped by collection site, and UCI-HAR; the dashed line is $y=\kappa$.
\textbf{Right:} the leakage gap of a disease-trained RF along the sweeps, and UCI-HAR's
RF gap.}
\label{fig:kappactrl}
\end{figure}

\subsection{The leakage gap}\label{sec:gap}

\begin{table*}[t]
\setlength{\tabcolsep}{5pt}
\centering
\small
\begin{tabular}{lcccccccc}
\toprule
Task & $\tilde\rho$ & $\kappa$ & $\pi_{\max}$ & $\Lambda$ & 95\% CI & $P(\Lambda{>}0)$ & \textbf{Id-only} & Best rec. \\
\midrule
gaitndd 4-class & \val{rhot_ndd4} & 1.000 & 0.326 & \textbf{\val{cr_lam_ndd4}} & \val{cr_bci_ndd4} & \val{cr_bp_ndd4} & \textbf{96.1} & 92.6 \\
gaitndd ctrl/dis. & \val{rhot_nddcd} & 1.000 & 0.729 & \textbf{\val{cr_lam_nddcd}} & \val{cr_bci_nddcd} & \val{cr_bp_nddcd} & \textbf{97.9} & 95.4 \\
gaitpdb PD/ctrl & \val{rhot_pdb} & 1.000 & 0.580 & \textbf{\val{cr_lam_pdb}} & \val{cr_bci_pdb} & \val{cr_bp_pdb} & \textbf{99.3} & 99.3 \\
PD voice$^\dagger$ & \val{rhot_voice} & 1.000 & 0.754 & \val{cr_lam_voice} & \val{cr_bci_voice} & \val{cr_bp_voice} & \textbf{96.4} & 90.4 \\
UCI EEG (alcoholic/ctrl) & \val{rhot_eegalc} & 1.000 & 0.617 & \textbf{\val{cr_lam_eegalc}} & \val{cr_bci_eegalc} & \val{cr_bp_eegalc} & \textbf{94.6} & 82.7 \\
UCI-HAR & \val{rhot_har} & 0.172 & 0.189 & \val{cr_lam_har} & \val{cr_bci_har} & \val{cr_bp_har} & 18.2 & 98.4 \\
\bottomrule
\end{tabular}

\vspace{2pt}
{\small $^\dagger$Suggestive only: 32 speakers, interval crosses $0$. HAR's
$\kappa$ uses the training-fold modal label, hence $0.17$ vs.\ the whole-data value
\val{kappa_har} in \tabx{tab:crossdomain}{A2}.\par}
\normalsize
\caption{\textbf{The identity-only classifier.} It re-identifies the test subject with a
random-forest probe and outputs that subject's modal \emph{training} label. $\tilde\rho$
is the single probe of Definition~4 (one RF over all subjects, the same probe for every
task). $\Lambda=\tilde\rho\kappa-\pi_{\max}$; the interval is a subject-level bootstrap
(2,000 resamples, no refits) and $P$ is the bootstrap share with $\Lambda>0$. Bold
$\Lambda$: interval above $0$. Window-level; Id-only and Best rec.\ in \%.}
\label{tab:oracle}
\end{table*}

Record-wise CV is optimistic for every model and task (Figure~\ref{fig:gap};
\tabx{tab:leakage}{A1}). On gaitndd four-class, the RF reaches \val{ndd_rf_record}
record-wise but \val{ndd_rf_subject} subject-wise (window-level) and \val{ndd_rf_loso} under LOSO
(subject vote); on gaitpdb, the RF, the best model under LOSO, falls from
\val{pdb_best_record} record-wise to \val{pdb_best_loso} under LOSO. The RF's
\val{gap_ndd4_rf}-point gaitndd gap has corrected $p=\val{p_ndd4_rf}$; the logistic regression's
\val{gap_nddcd_logreg}-point gap on gaitndd control-vs-disease, among the smallest, has
corrected $p=\val{p_nddcd_logreg}$ although its naive $p$ is $\val{pnaive_nddcd_logreg}$.
The leakage-free references are modest: LOSO RF accuracy (subject vote) is \val{boot_ndd4_rf} on gaitndd
four-class (95\% subject bootstrap \val{bootci_ndd4_rf}) and \val{boot_pdb_rf} on gaitpdb
(\val{bootci_pdb_rf}) against a \val{maj_pdb} baseline.

\paragraph{Not near-duplicate memorization.} With a non-overlapping stride, so that no two
windows share a sample, \val{ov_pdb_retain}\% of the gaitpdb gap and \val{ov_ndd_retain}\%
of the gaitndd gap remain, and subjects stay re-identifiable (\val{ov_pdb_reid_no},
\val{ov_ndd_reid_no}). What the split shares is the person, not the segment.

\subsection{The identity-only classifier}\label{sec:oracle}
Under a record-wise split, we train a probe to predict \emph{which subject} a window came
from and output that subject's modal training label (Algorithm~\ref{alg:audit}).
Table~\ref{tab:oracle} and Figure~\ref{fig:idonly} report it, window-level. On gaitpdb, it
attains \val{idonly_pdb}, matching the best record-wise model trained on the diagnosis
(\val{bestrec_pdb}), while the best subject-disjoint model reaches \val{besthon_pdb} (window-level)
against a \val{maj_pdb} baseline. On gaitndd four-class, it attains \val{idonly_ndd4},
above every disease-trained model's record-wise score (best \val{bestrec_ndd4}). On
voice, it reaches \val{idonly_voice}, but its interval for $\Lambda$ crosses zero and its
subject-disjoint accuracy is only \val{besthon_voice} against a \val{maj_voice} baseline,
so we treat voice as suggestive. On UCI-HAR, where $\kappa$ is small, the construction
collapses to \val{idonly_har}, near the \val{maj_har} majority rate, while real models score
\val{bestrec_har}.

Two classifiers reaching the same accuracy do not show that one explains the other; the
claim concerns the measurement. On the $\kappa=1$ datasets, the record-wise score is
attainable without a diagnostic model, so it cannot separate a model that learned the
disease from one that recognizes people. On HAR, the construction attains nothing, so
the record-wise number there, though inflated by \val{har_gap_max} points, reflects a
learned task. Identity-only accuracy is at or above $\tilde\rho\kappa$ on all
\val{oracle_nfolds} folds (\figx{fig:bound}{A3}).

\paragraph{Permutation tests.} \citet{chaibubneto2019} test a trained model. The
\emph{unrestricted} null, which shuffles labels across windows, declares the leaked
gaitndd score significant ($p\val{perm_ndd4_un_p}$). The \emph{restricted} null, which
permutes the diagnosis among subjects, is not significant on either gait task
($p=\val{perm_ndd4_re_p}$ and \val{perm_pdb_re_p}), in agreement with $\Lambda$. On EEG, the
two disagree. The restricted test is significant (RF, one 5-fold run, 100 permutations: record-wise
\val{cr_perm_eegalc_obs} against a null mean of \val{cr_perm_eegalc_re_null},
$p=\val{cr_perm_eegalc_re_pfrac}$, the smallest value 100 permutations allow), which, read
as a leakage check, would let the record-wise score stand; $\Lambda>0$ says it should not, and subject-disjoint accuracy is
\val{eeg_besthon}. Both are right about their own question. The RF learned some disease
signal (\val{eeg_besthon} against a \val{eeg_maj} baseline), and its record-wise score is
still inflated. The null measures what one RF extracts from identity under permuted
labels, far below what the protocol admits (identity-only \val{eeg_idonly}), so a model
that uses identity weakly passes (\appx{app:perm}{I}). On voice, the restricted test is
borderline (\val{cr_perm_voice_obs} against \val{cr_perm_voice_re_null},
$p=\val{cr_perm_voice_re_pfrac}$; $p=\val{cr_perm_voice3_re_p}$ with the 3-fold CV used for
voice elsewhere) and the interval for $\Lambda$ crosses zero, so neither gives a firm verdict.

\subsection{Controlled variation of $\kappa$}\label{sec:kappa}
Across datasets, $\kappa$ takes essentially two values, $1$ and \val{kappa_har}, which
admits the reading that gait leaks and HAR does not. We therefore vary $\kappa$ on the two
gait datasets, then check two controls that vary it with the task intact.

\paragraph{The sweep.} On each gait dataset, we relabel each window independently,
keeping the subject's label with probability $q'$ and otherwise drawing uniformly. This
sweeps $\kappa$ from chance to $1$ without changing $X$, so re-identifiability is fixed
(gaitndd: mean $\tilde\rho=\val{ks_ndd_rho}$, s.d.\ \val{ks_ndd_rhosd}; gaitpdb: \val{ks_pdb_rho}). The identity-only accuracy
stays within \val{ks_ndd_mae} points of $\tilde\rho\kappa$ on average on gaitndd (\val{ks_pdb_mae}
on gaitpdb), which is close to tautological. The informative result is that the gap of a
disease-trained RF tracks $\kappa$: on gaitndd ($r=\val{ks_ndd_corrkg}$) it falls from
\val{ks_ndd_gaphi} points at $\kappa=\val{ks_ndd_kmax}$ to \val{ks_ndd_gaplo} at
$\kappa=\val{ks_ndd_kmin}$, and on gaitpdb ($r=\val{ks_pdb_corrkg}$) from \val{ks_pdb_gaphi} to \val{ks_pdb_gaplo} (Figure~\ref{fig:kappactrl}, right; each point is one 5-fold run, so the
value at $\kappa=1$ differs from the five-repeat average in \S\ref{sec:gap}). Randomizing labels also destroys the
task, so the sweep alone cannot separate ``identity stopped helping'' from ``nothing
helps''.

\paragraph{Two controls with the task intact.} \emph{Site grouping on gaitpdb:} the
dataset pools three studies; running the audit with collection site in place of subject
leaves the data untouched. Site is as recoverable as subject ($\tilde\rho=\val{site_rho}$
vs.\ \val{rhot_pdb}), but PD is the modal label at every site, so $\kappa$ falls from 1 to
\val{site_kappa}, $\Lambda=\val{site_lam}$ (subject: \val{lam_pdb}), and the identity-only
classifier built on site returns \val{site_idonly}, the baseline. \emph{UCI-HAR:}
$\kappa=0.17$ while the task stays learnable (\val{besthon_har} subject-disjoint), and
the identity-only classifier falls to \val{idonly_har}. In both, identity-only accuracy
follows $\kappa$, not identifiability, as the product predicts
(Figure~\ref{fig:kappactrl}, left).

\paragraph{EEG, audited before training.} Two facts about the UCI alcoholism EEG
corpus~\citep{begleiter1999eeg} hold before any model is trained: the label is a subject
property ($\kappa=1$), and EEG identifies people. Using the same generic per-channel
statistics as for gait, single trials re-identify the \val{eeg_nsubj} subjects at
\val{eeg_reid} (chance \val{eeg_reid_chance}), $\Lambda=\val{cr_lam_eegalc}$ with
bootstrap interval \val{cr_bci_eegalc}, and the identity-only classifier reaches
\val{eeg_idonly}, above the best record-wise model trained on the diagnosis
(\val{eeg_bestrec}). Unlike voice, the task is learnable (\val{eeg_besthon}
subject-disjoint), so the benchmark is both learnable and compromised.

\paragraph{Probe sensitivity and intervals.} We ran 10 probes per task: $k$-NN, logistic
regression and RF at three capacities each, plus an MLP (\tabx{tab:probes}{A12}). Weak
probes miss: $k$-NN ($k=5$) re-identifies EEG subjects at \val{cr_rho_eegalc_knn5}, and a
depth-3 RF gives $\Lambda=\val{cr_lam_pdb_rfd3}$ on gaitpdb; the voice MLP is a
degenerate fit ($\tilde\rho=\val{cr_rho_voice_mlp}$, training re-ID
\val{cr_train_voice_mlp}). Misses run one way, since every alarm is witnessed by an
identity-only classifier beating the baseline on held-out records. By point estimate,
every $\kappa=1$ task has $\Lambda>0$ under at least three of the four probe families and
HAR under none of the 10. Requiring the bootstrap interval to exclude zero is stricter:
gaitndd four-class and gaitpdb still fire under all four families and EEG under three,
gaitndd control-vs-disease only under the two deeper RF probes, and voice under none.
With the max over the 10 probes taken inside each bootstrap resample, the intervals
change no verdict (EEG: \val{cr_nci_eegalc}, from the logistic-regression probe at
$\tilde\rho=\val{cr_rho_eegalc_lr1}$; voice: \val{cr_nci_voice}).

\subsection{Limits of subject-disjoint splitting}\label{sec:elmaachi}
Three gaitpdb papers that state subject-disjoint splits report results above our LOSO
baseline of \val{pdb_best_loso} (\citealp{elmaachi2020convnet}, 98.7\%;
\citealp{afzal2025crisp}, 98.3\%; \citealp{choi2026subjectwise}, AUC 0.94;
\tabx{tab:lit}{A3}), which identity leakage under a subject-disjoint split cannot
explain. The code of \citet{elmaachi2020convnet} is public. We read the released training and fold-construction code
and reimplemented its two relevant choices inside our reimplementation of their
architecture and schedule (\appx{app:elmaachi}{F}, \tabx{tab:elmaachi}{A6}).

\begin{table}[tb]
\centering
\small
\setlength{\tabcolsep}{4pt}
\begin{tabular}{lc}
\toprule
Protocol & Segment acc. \\
\midrule
As published & 98.7 \\
File-wise folds, selection & \val{cr_em_file_segtab} \\
Subject folds, selection$^\ast$ & \val{em_faith_seg_tab} \\
Subject folds, inner validation$^\ast$ & \val{em_corr_seg_tab} \\
Record-wise segments$^\ast$ & \val{em_rec_seg_tab} \\
\midrule
Identity-only, file-wise folds & \val{cr_em_io_alltab} \\
Identity-only, record-wise$^\ast$ & \val{em_idonly_tab} \\
\bottomrule
\end{tabular}
\normalsize
\caption{Reimplementing \citet{elmaachi2020convnet} on gaitpdb (segment accuracy, \%).
``Selection'': the checkpoint is chosen on the reported fold, as in the released code.
Rows marked $^\ast$ come from our first reimplementation runs (\appx{app:elmaachi}{F});
the file-wise row differs from the first $^\ast$ row only in fold construction. Identity-only rows train on no diagnosis labels.
Mean $\pm$ s.d.\ over seeds where more than one seed was run.}
\label{tab:emmain}
\end{table}

\paragraph{Folds over walk files.} The released code forms folds over walk files, not
subjects: per class, the file list is shuffled and cut into ten parts. gaitpdb has 306
walk files from 165 subjects, so a subject's other walks usually stay in training:
\val{cr_em_share} of test segments come from such a subject. A label-free RF probe
re-identifies those segments at \val{cr_em_reid_in} (\val{cr_em_reid_range} over three fold
shuffles), and the identity-only classifier is
right on \val{cr_em_io_in} of them against an \val{cr_em_maj_in} majority rate on the same
segments ($\Lambda=\val{cr_em_lam_in}$, computed on these segments only). Over all test
segments it scores \val{cr_em_io_all} against a \val{cr_em_maj_all} majority rate. With
file-wise folds, our reimplementation reaches \val{cr_em_file_seg} segment accuracy
(one seed), against \val{em_faith_seg_ms} with subject-level folds and the same
selection rule (Table~\ref{tab:emmain}): \val{cr_em_gain_pts} points, or
\val{cr_em_gap_share} of the distance to the published 98.7\%. Under file-wise folds, the
network scores \val{cr_em_file_acc_in} on segments whose subject is in training and
\val{cr_em_file_acc_out} on the rest, so the gain comes from the subjects the split shares.
The rest of the distance to 98.7\% remains unexplained.

\paragraph{Selection on the reported fold.} The released code keeps the checkpoint with
the best accuracy on the held-out fold and reports that fold. This selection channel is
distinct from identity and survives subject-disjoint splitting: moving early stopping
onto whole subjects held out from the training fold costs \val{em_sel_pts_ms} points at
segment level (\val{em_faith_seg_ms}~$\to$~\val{em_corr_seg_ms}, \val{em_sel_nseeds} seeds).
The same architecture reaches \val{em_rec_seg} record-wise, so capacity is not the
binding constraint, and holding out a whole collection site costs a further
\val{site_penalty} points (\appx{app:site}{G}). Splitting by subject is necessary, not
sufficient.

\subsection{Two ineffective remedies}\label{sec:robust}
A 1D-CNN on the raw signal still shows gaps of \val{cnn_ndd4_gap} and \val{cnn_pdb_gap}
points and does not raise the subject-disjoint ceiling (\val{cnn_pdb_subject} vs.\
\val{besthon_pdb}; \appx{app:cnn}{K}). Per-subject $z$-scoring suppresses identity on
gaitndd only by destroying the disease signal (subject-disjoint accuracy falls to the
\val{maj_ndd4} majority rate while a \val{mit_ndd4_pz_gap}-point gap survives), and on
gaitpdb it does not suppress identity (\appx{app:mitigation}{L}). The remedy is
evaluation design, not feature sanitization.

\section{Discussion}
\paragraph{What the audit decides when subject IDs are known.} A subject-disjoint split
fixes one's own experiment, but it cannot (a) say whether an existing record-wise number
is evidence: $\Lambda$ audits published results from public data (\tabx{tab:lit}{A3});
(b) pick the grouping variable: on gaitpdb, site is as recoverable as subject, yet
$\Lambda$ is \val{site_lam} for site and \val{lam_pdb} for subject; or (c) say whether a
benchmark can be won without the task: yes on gaitndd four-class ($\Lambda=\val{lam_ndd4}$), no on HAR
($\Lambda=\val{lam_har}$).

\paragraph{Recommendations.} (1) Evaluate subject-disjoint, ideally with LOSO, and state
the protocol; $\Lambda\le0$ does not license otherwise. (2) Treat the subject as the unit
of prediction and of uncertainty. (3) Select models on inner folds of training subjects,
never on the reported fold. (4) Use corrected tests for CV comparisons. (5) Report
$\Lambda$ with a subject-bootstrap interval. (6) If the identity-only classifier matches
a model's score, that score is not evidence about the model.

\section{Limitations}
The other repeated-measurement benchmarks we name remain untested, and EEG is a single
out-of-sample check. The $\kappa$ sweep cannot vary $\tilde\rho$ without altering the
features, so that half of the product rests on cross-dataset variation and the site
control. Both gait datasets are small, voice is too small for a verdict, and the
site-shift penalty rests on three sites. Part of the distance between our
reimplementation and the published 98.7\% remains unexplained, as do the two other
gaitpdb results, whose code we have not examined. Subject IDs are required; recovering
pseudo-IDs by clustering where $\tilde\rho$ is high is future work. Finally, since
$\tilde\rho$ and $\kappa$ are estimated and a probe can only understate $\tilde\rho$,
Prop.~\ref{prop:gap} bounds what a leaky protocol admits, not what a given model attains.

\section{Conclusion}
Whether identity leakage makes record-wise cross-validation inadmissible depends on
$\tilde\rho\kappa$, which is measurable before the target model is trained. The
classifier the bound describes matches or exceeds every disease-trained model we ran on
both gait datasets, which shows what the protocol permits rather than what a model has
learned. A subject-disjoint split is necessary, but because $\Lambda$ covers one
channel, it is not sufficient.

\bibliography{references}

\appendix
\section*{Technical Appendix}
\setcounter{figure}{0}
\setcounter{table}{0}
\renewcommand{\thetable}{A\arabic{table}}
\renewcommand{\thefigure}{A\arabic{figure}}

\begin{table*}[t]
\setlength{\tabcolsep}{5pt}
\centering
\small
\caption{Window-level accuracy under record-wise (Rec) and subject-wise (Sub) cross-validation, with the leakage gap $\Delta=\text{Rec}-\text{Sub}$ (percentage points). Record-wise evaluation is optimistic for every model and every task. The gap is not monotone in model capacity, since on gaitpdb the RBF-SVM and MLP gaps exceed the random forest's, and we make no such claim: capacity governs how thoroughly a model exploits the identity channel, while what the channel makes available is $\tilde\rho\kappa$.}
\label{tab:leakage}
\begin{tabular}{lccccccccc}
\toprule
Model & \multicolumn{3}{c}{gaitndd 4-class} & \multicolumn{3}{c}{gaitndd ctrl/dis.} & \multicolumn{3}{c}{gaitpdb PD/ctrl} \\
\cmidrule(lr){2-4}\cmidrule(lr){5-7}\cmidrule(lr){8-10}
 & Rec & Sub & $\Delta$ & Rec & Sub & $\Delta$ & Rec & Sub & $\Delta$ \\
\midrule
Logistic reg. & 76.8 & 59.6 & 17.2 & 87.0 & 78.7 & 8.3 & 92.6 & 72.6 & 20.0 \\
Linear SVM & 79.4 & 60.5 & 18.9 & 87.6 & 78.6 & 8.9 & 93.3 & 71.6 & 21.7 \\
RBF SVM & 85.1 & 62.4 & 22.7 & 90.5 & 80.4 & 10.2 & 99.3 & 73.4 & 25.9 \\
Random forest & 92.6 & 63.7 & 29.0 & 95.4 & 84.1 & 11.3 & 98.6 & 75.7 & 22.8 \\
MLP & 83.3 & 62.1 & 21.2 & 90.1 & 81.9 & 8.2 & 99.1 & 74.4 & 24.7 \\
\midrule
Majority baseline & \multicolumn{3}{c}{32.6\%} & \multicolumn{3}{c}{72.9\%} & \multicolumn{3}{c}{58.0\%} \\
\bottomrule
\end{tabular}
\end{table*}
\begin{table*}[t]
\setlength{\tabcolsep}{5pt}
\centering
\small
\caption{The audit across five datasets and four sensing modalities. Identity is highly recoverable in every one, since subjects are separable from a single window even within a diagnostic class, yet the leakage gap (record-wise $-$ subject-disjoint accuracy) is large only where identity determines the label ($\kappa=1$). The ordering matches the $\tilde\rho\kappa$ bound of Prop.~\ref{prop:gap}: gait, voice and EEG ($\kappa=1$) inflate strongly, HAR ($\kappa=\val{kappa_har}$) barely at all, despite HAR subjects being as identifiable as anyone's. \textbf{UCI EEG (bold) is an out-of-sample test}: $\kappa=1$ and $\rho\gg$ chance were both known from the dataset's structure before any model was trained, so Prop.~\ref{prop:gap} predicted a large gap, and a small one would have falsified it. The features are generic per-channel statistics like those used for gait, not tuned to EEG. Leak.\ gap is the largest record-wise minus subject-disjoint gap over the five models; VGRF is vertical ground reaction force. Re-ID and ILI are both minima over label classes.}
\label{tab:crossdomain}
\begin{tabular}{llccccc}
\toprule
Dataset & Modality & $\kappa$ & Subj.\ label & Min within-cls re-ID & ILI & Leak.\ gap \\
\midrule
gaitndd & force (stride) & 1.00 & yes & 95.0\% & 0.95 & 29.0 pts \\
gaitpdb & force (VGRF) & 1.00 & yes & 99.8\% & 1.00 & 25.9 pts \\
PD voice & phonation & 1.00 & yes & 83.7\% & 0.83 & 10.3 pts \\
\textbf{UCI EEG} & \textbf{EEG (64ch)} & \textbf{1.00} & \textbf{yes} & \textbf{86.9\%} & \textbf{0.87} & \textbf{17.8 pts} \\
UCI-HAR & IMU (phone) & 0.20 & no & 80.2\% & 0.80 & 5.6 pts \\
\bottomrule
\end{tabular}
\end{table*}
\begin{table*}[t]
\setlength{\tabcolsep}{5pt}
\centering
\small
\caption{\textbf{Auditing reported results.} For each paper we verified the reported accuracy and the sentence describing the split. ``Not stated'' means we found no statement of subject-disjoint splitting; it is not a claim that the paper leaked. The comparison rows are ours: on gaitndd, a disease-blind identity-only classifier reaches \val{idonly_ndd4} on the 4-class task, so any 4-class number at or below that, reported without a subject-disjoint protocol, cannot be distinguished from identity leakage. On gaitpdb, the three papers we found \emph{do} state subject-disjoint splits, and their results exceed our subject-disjoint baselines. For El Maachi et al., whose code is public, folds formed over walk files and checkpoint selection on the reported fold explain part of the difference (Appendix~\ref{app:elmaachi}).}
\label{tab:lit}
\begin{tabular}{lllcc}
\toprule
Study & Data & Task & Reported (\%) & Subj.-disjoint stated? \\
\midrule
\citet{nguyen2020entropy} & gaitndd & 4-class & 99.7 & Not stated \\
\citet{erdas2024qr} & gaitndd & 4-class & 84.7 & Not stated \\
\citet{elmaachi2020convnet} & gaitpdb & PD vs.\ control & 98.7 & \textbf{Yes} \\
\citet{afzal2025crisp} & gaitpdb & PD vs.\ control & 98.3 & \textbf{Yes} \\
\citet{choi2026subjectwise} & gaitpdb & PD vs.\ control & AUC 0.94 & \textbf{Yes} \\
\midrule
\multicolumn{5}{l}{\emph{This work, same datasets:}} \\
\;\;identity-only (no diagnosis labels) & gaitndd & 4-class & \val{idonly_ndd4} & n/a (record-wise) \\
\;\;identity-only (no diagnosis labels) & gaitpdb & PD vs.\ control & \val{idonly_pdb} & n/a (record-wise) \\
\;\;LOSO baseline & gaitndd & 4-class & \val{boot_ndd4_rf} & \textbf{Yes} \\
\;\;LOSO baseline & gaitpdb & PD vs.\ control & \val{pdb_best_loso} & \textbf{Yes} \\
\bottomrule
\end{tabular}
\end{table*}

\section{Proof of Proposition~\ref{prop:power}}\label{app:proof}
Suppose $\rho=1$ and $\kappa=1$, so $y=\ell(s)$. The two families of joint laws are:
\begin{itemize}\itemsep0pt
\item[(A)] \emph{no task information}: $\ell(s)\sim\pi$ i.i.d.\ and
$\ell \perp \{P_{x\mid s}\}_{s\in\mathcal{S}}$;
\item[(B)] \emph{task information}: $\ell(s)=\varphi(P_{x\mid s})$ for a functional
$\varphi$ shared by all subjects, and $P_{x\mid s}$ is identifiable from a subject's
records (the assumption stated in Prop.~\ref{prop:power}).
\end{itemize}
Write $\pi_{\max}=\max_c \pi_c$.

\paragraph{Record-wise accuracy is $1$ under both.} Since $\rho=1$ there is a measurable
$g$ with $g(x)=s$ almost surely, and $y=\ell(s)$, so $\ell\circ g$ predicts $y$ from $x$
with probability $1$. A record-wise protocol in which every subject has training records
identifies $\ell$ on all of $\mathcal{S}$, so this predictor is realizable. The argument
uses nothing about the relation between $\ell$ and $\{P_{x\mid s}\}$, so it holds in both
families.

\paragraph{Under (A), no algorithm beats the prior on an unseen subject.} Let $s^\star$
be absent from the training data $\mathcal{D}$, generated from
$\mathcal{S}\setminus\{s^\star\}$, and let $f(\cdot\,;\mathcal{D})$ be the output of any
learning algorithm. In (A), $\ell(s^\star)\sim\pi$ is independent of $\{P_{x\mid s}\}$ and
of the other subjects' labels, hence of $(\mathcal{D}, x^\star)$ with
$x^\star\sim P_{x\mid s^\star}$. Writing $\hat y = f(x^\star;\mathcal{D})$,
\[
\Pr[\hat y = y^\star]
= \mathbb{E}\big[\Pr[\ell(s^\star)=\hat y \mid \mathcal{D}, x^\star]\big]
= \mathbb{E}\big[\pi_{\hat y}\big] \le \pi_{\max}.
\]
This is a statement about learning, quantified over algorithms; the Bayes rule of the
joint law, which knows $\ell$, would also be perfect on $s^\star$. The subject-disjoint
protocol is what withholds $\ell(s^\star)$ from the learner.

\paragraph{Under (B), a subject-disjoint predictor can be perfect.} The map
$P_{x\mid s}\mapsto\ell(s)$ is shared across subjects and estimable from the training
subjects. By the identifiability assumption, a predictor that estimates
$\hat P_{x\mid s^\star}$ from the test subject's records and applies $\varphi$ attains
accuracy $1$ on $s^\star$.

\paragraph{Conclusion.} Record-wise accuracy equals $1$ in both families, while
subject-disjoint accuracy is at most $\pi_{\max}$ in (A) and can be $1$ in (B), so
record-wise accuracy carries no information about which family generated the data.
$\qed$

\section{The audited reports in detail}\label{app:lit}
Table~\ref{tab:lit} lists, for each paper, the reported figure and the sentence describing
its split. \citet{nguyen2020entropy} report up to 99.7\% four-class under 10-fold CV over
windowed data, and \citet{erdas2024qr} 84.7\% four-class under 10-fold CV over 15{,}092
samples from 64 subjects. A four-class accuracy at or below our identity-only accuracy
(\val{idonly_ndd4}), reported without a subject-disjoint protocol and with a comparable
feature set and model class, cannot be distinguished from identity leakage. The 99.7\%
of \citet{nguyen2020entropy} is \emph{above} that value, so by our own reasoning
identity leakage alone does not account for it: either their representation
re-identifies subjects better than ours, or a second channel is open (their windows
overlap and are split across folds, temporal leakage in Appendix~\ref{app:taxonomy}). We
cannot decide between these without their pipeline. For the gaitpdb rows, see
Appendix~\ref{app:elmaachi}.

\section{Leakage channels in repeated-measurement data}\label{app:taxonomy}
\begin{itemize}\itemsep1pt
\item \textbf{Subject (identity) leakage.} Records of one subject span train and test
(this paper). Closed by subject-disjoint protocols.
\item \textbf{Selection leakage.} Early stopping, checkpoint choice or hyperparameter
search on the reported fold. Not closed by subject-disjoint splitting
(\S\ref{sec:elmaachi}); closed by an inner split over training subjects.
\item \textbf{Session, device or site leakage.} Records from one session, sensor or site
span the split. Closed by grouping on that variable.
\item \textbf{Temporal leakage.} Future records inform predictions about the past, for
example overlapping windows split across folds. Closed by forward-chaining splits.
\item \textbf{Preprocessing and normalization leakage.} A transform (feature selection,
scaling, resampling) fit on train and test together. Closed by fitting inside the
training fold.
\item \textbf{Augmentation leakage.} Augmented copies of one record on both sides.
\end{itemize}

\section{Materials and methods}\label{app:methods}
\paragraph{Statistics.} Per-fold CV scores are dependent, so we test gaps with the
corrected resampled $t$-test of \citet{nadeau2003inference} and report the naive $p$ for
contrast. For LOSO the subject is the sampling unit, and accuracy intervals are percentile
bootstraps over subjects (10{,}000 resamples). For $\Lambda$ (Table~\ref{tab:oracle}) we
keep each record's out-of-fold probe prediction from one CV run and resample subjects
2{,}000 times; every record of a drawn subject enters with that subject's multiplicity,
and $\tilde\rho$, $\kappa$ and $\pi_{\max}$ are recomputed on each resample without
refitting (Appendix~\ref{app:probes}).
\paragraph{gaitndd.} Stride-interval series from \val{nsubj_ndd} subjects (16 controls,
15 PD, 20 HD, 13 ALS)~\citep{hausdorff2000}, about five minutes of walking each: left and
right stride, swing and stance intervals (seconds and \% of stride) and double-support
time, twelve channels per stride. Strides whose left or right stride interval deviates
from the record median by more than four scaled median absolute deviations (turning
artifacts) are discarded, identically for all groups.
\paragraph{gaitpdb.} Vertical ground-reaction force from \val{nsubj_pdb} subjects (72
controls, 93 PD) pooled from three studies~\citep{yogev2005,hausdorff2007,frenkeltoledo2005},
eight sensors under each foot plus per-foot totals (18 channels) at \SI{100}{\hertz}
during a self-paced walk of about two minutes. We use the standard self-paced walk
(suffix \texttt{\_01}) and discard the first \SI{5}{\second}. Labels come from the file
name.
\paragraph{Windowing and features.} gaitndd: 20 strides, 50\% overlap; gaitpdb:
\SI{5}{\second}, 50\% overlap; identical for every protocol. Per channel: mean, standard
deviation, coefficient of variation, median, interquartile range, range, skewness,
kurtosis and lag-1 autocorrelation, with left/right asymmetry indices for stride, swing
and stance (gaitndd) and for total foot force (gaitpdb); for gaitpdb also the dominant gait-band frequency, its spectral power share
and a stride-regularity index from each total-force channel. This gives \val{nfeat_ndd}
features for gaitndd and \val{nfeat_pdb} for gaitpdb.
\paragraph{Metrics.} Accuracy, macro-$F_1$ and one-vs-rest macro AUC. Window-level
metrics are means with 95\% normal intervals across folds and repeats (5-fold CV repeated
2 to 10 times); LOSO yields one prediction per subject.
\paragraph{Re-identification probe.} We relabel each window with its subject and
measure closed-set re-identification under a window split stratified on subject (each
subject in train and test, as in the leaky protocol), overall and within each class.
\paragraph{Compute.} Everything except the 1D-CNN (Appendix~\ref{app:cnn}) and the El
Maachi reimplementation (Appendix~\ref{app:elmaachi}) runs on a desktop CPU. The other
CNN runs (Table~\ref{tab:elmaachi}, upper block) used one RTX 2060; of the ten folds of the file-wise run of
Appendix~\ref{app:elmaachi}, two were trained on a CPU and eight on the same RTX 2060.

\begin{table}[t]
\centering
\small
\caption{Closed-set subject re-identification accuracy from a single gait window, overall and within each diagnostic class, versus chance. High within-class identifiability is the leakage channel exploited by record-wise splitting.}
\label{tab:reid}
\begin{tabular}{llccc}
\toprule
Dataset & Subset & Re-ID acc. & Chance & Ratio \\
\midrule
gaitndd & overall & 93.3\% & 1.56\% & 60$\times$ \\
 & within control & 95.7\% & 6.25\% & 15$\times$ \\
 & within pd & 96.4\% & 6.67\% & 14$\times$ \\
 & within hd & 95.0\% & 5.00\% & 19$\times$ \\
 & within als & 98.2\% & 7.69\% & 13$\times$ \\
\midrule
gaitpdb & overall & 99.2\% & 0.61\% & 164$\times$ \\
 & within control & 100.0\% & 1.39\% & 72$\times$ \\
 & within pd & 99.8\% & 1.08\% & 93$\times$ \\
\bottomrule
\end{tabular}
\end{table}
\begin{table}[t]
\centering
\small
\setlength{\tabcolsep}{4pt}
\caption{Subject-disjoint (LOSO) reference performance, at the subject level (majority vote over each subject's windows, the rule used for every subject-level number in this paper). Accuracy, macro-$F_1$ and AUC for the logistic-regression and random-forest baselines; these are the numbers a deployed screen would face. Per-class confusion matrices and the gaitpdb ROC and reliability curves appear in Figure~\ref{fig:honest}.}
\label{tab:honest}
\begin{tabular}{llccc}
\toprule
Task & Model & Acc. & macro-$F_1$ & AUC \\
\midrule
gaitndd 4-class & Logistic reg. & 62.5\% & 0.62 & 0.84 \\
 & Random forest & 68.8\% & 0.68 & 0.87 \\
\midrule
gaitndd ctrl/dis. & Logistic reg. & 81.2\% & 0.75 & 0.92 \\
 & Random forest & 85.9\% & 0.79 & 0.92 \\
\midrule
gaitpdb PD/ctrl & Logistic reg. & 72.7\% & 0.73 & 0.80 \\
 & Random forest & 75.8\% & 0.75 & 0.85 \\
\bottomrule
\end{tabular}
\end{table}

\begin{figure*}[t]
\centering
\includegraphics[width=\textwidth]{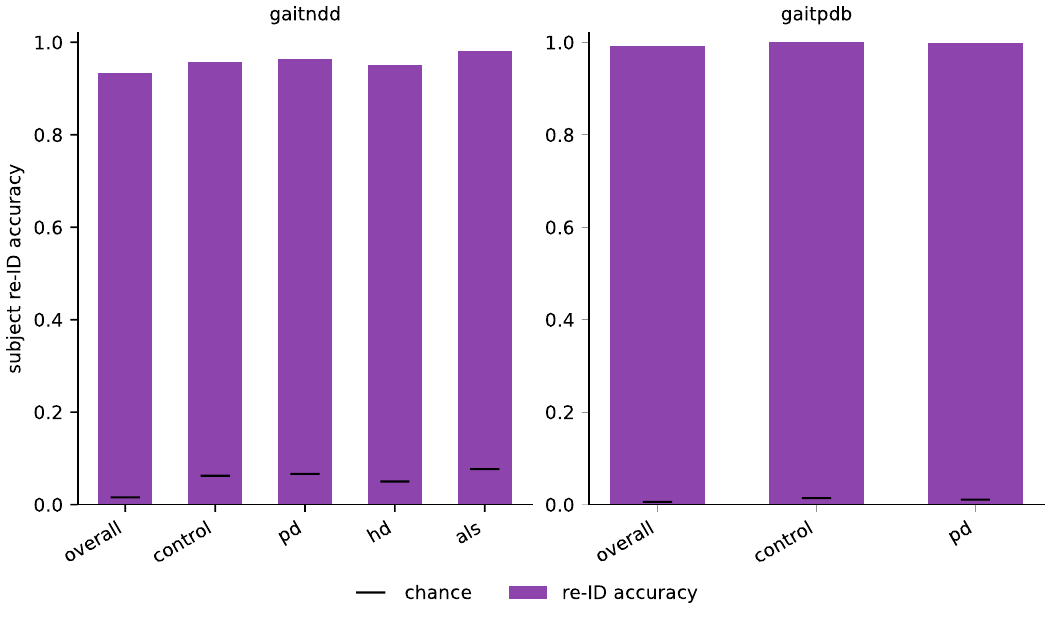}
\caption{Closed-set subject re-identification accuracy from a single gait window,
overall and within each diagnostic class, versus chance (black ticks).}
\label{fig:reid}
\end{figure*}

\begin{figure*}[t]
\centering
\includegraphics[width=\textwidth]{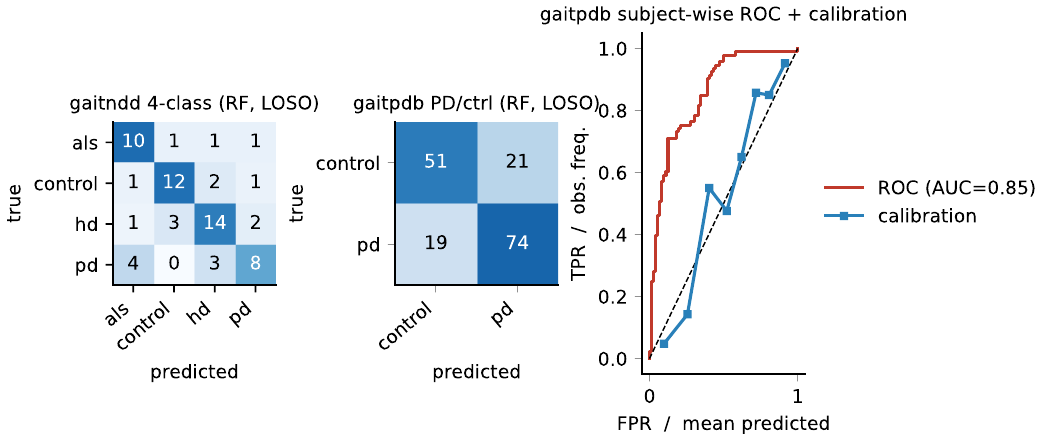}
\caption{Subject-disjoint (LOSO, subject-level) performance: confusion matrices for the
gaitndd four-class and gaitpdb binary tasks, and the gaitpdb ROC and reliability
curves.}
\label{fig:honest}
\end{figure*}

\section{The bound fold by fold}\label{app:bound}
\begin{figure*}[t]
\centering
\includegraphics[width=\textwidth]{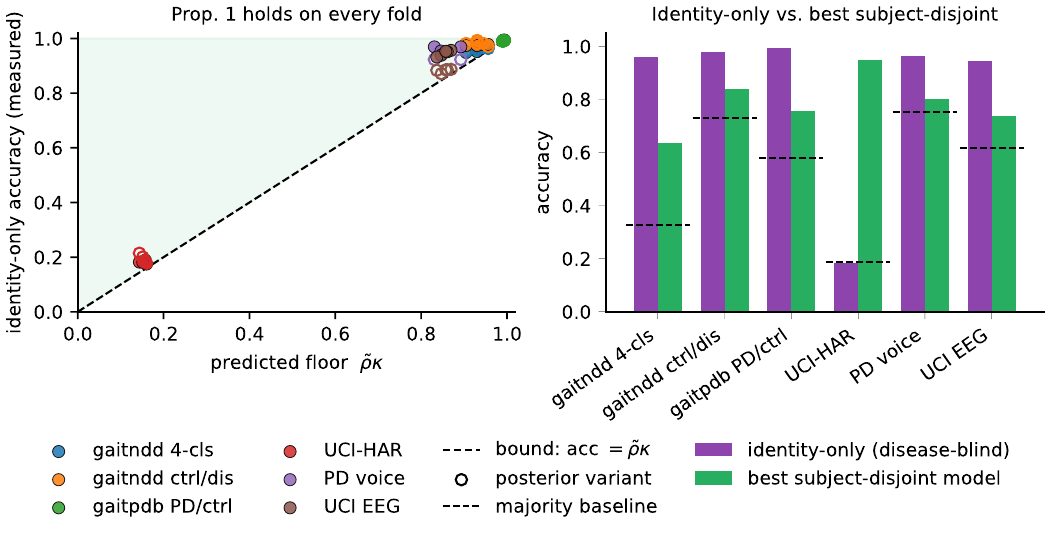}
\caption{\textbf{Left:} every CV fold of every dataset, the floor $\tilde\rho\kappa$ (x)
versus the accuracy of the identity-only classifier (y); open markers are the posterior
variant. \textbf{Right:} the identity-only classifier against the best subject-disjoint
model and the majority baseline (window-level).}
\label{fig:bound}
\end{figure*}

Folds are 5-fold, except 3-fold on voice, whose speakers contribute about six recordings
each. The posterior variant of the identity-only classifier, which sums the probe's
posterior mass over subjects sharing a modal label, tracks the modal-label rule
(\val{idonlypost_ndd4} vs.\ \val{idonly_ndd4} on gaitndd). Re-running the classifier
under the label-stratified record-wise split of \S\ref{sec:gap} changes its accuracy by
at most \val{oracle_ls_maxdiff} points, and the bound still holds in \val{oracle_ls_holds}
cases. Figure~\ref{fig:bound} plots every fold: the floor $\tilde\rho\kappa$ against the
attained accuracy. Every point lies on or above $y=x$; the proposition concerns the
population, so a single fold could fall below through sampling noise without
contradicting it.

The error decomposition of the identity-only classifier is in Appendix~\ref{app:probes}.

\section{El Maachi et al.: reimplementation and released code}\label{app:elmaachi}
\begin{table*}[t]
\centering
\small
\caption{Reimplementing \citet{elmaachi2020convnet} on gaitpdb. Upper block: our first runs (GPU, one network per branch): subject-level folds and record-wise segments. Middle block: runs with the two choices of the released code (folds over walk files; checkpoint selection on the held-out fold), grouped-convolution implementation (CPU and GPU). Lower block: the identity-only classifier, which trains on no diagnosis labels. Mean $\pm$ s.d.\ over seeds where more than one seed was run. Segment accuracy is pooled over tested segments; for file-wise folds, six never-held-out files are not tested.}
\label{tab:elmaachi}
\begin{tabular}{lccc}
\toprule
Protocol & Segment acc.\ (\%) & Subject vote (\%) & seeds \\
\midrule
El Maachi et al., as reported & 98.7 & n/a & n/a \\
\;\;subject folds, selection on held-out fold & 80.0$\pm$0.2 & 81.2$\pm$1.7 & 2 \\
\;\;subject folds, inner validation from training subjects & 71.3$\pm$2.7 & 70.0$\pm$2.1 & 2 \\
\;\;record-wise segments & 98.3 & 100.0 & 1 \\
\midrule
\;\;file-wise folds, selection on held-out fold & 88.3 & 89.6 & 1 \\
\midrule
identity-only (no diagnosis labels), file-wise folds & 84.4 & n/a & 1 \\
identity-only (no diagnosis labels), record-wise & 98.9 & n/a & 1 \\
\bottomrule
\end{tabular}
\end{table*}
\paragraph{Reimplementation.} We reimplemented the architecture of
\citet{elmaachi2020convnet} from their Table~1: eighteen parallel 1D-convnet branches,
one per force channel (conv8, conv16, pool, conv16, conv16, pool, flatten, FC100; SELU;
dropout 0.5), concatenated into FC100, FC20 and one output. We follow their segmentation
(one-second segments at \SI{100}{\hertz}, 50\% overlap, all 306 walk files, \val{em_nseg}
segments) and their described optimizer (NAdam, learning rate $10^{-3}$, batch 800,
early-stopping patience 10 with best-weight restoration, learning rate halved and the
process repeated four times), with channel standardization from the training fold. The
three arms differ in one respect each: \textbf{subject folds, selection on the
held-out fold} (early stopping monitors the reported fold); \textbf{inner validation}
(early stopping monitors whole subjects held out from the training fold);
\textbf{record-wise} (segments split ignoring subject).

\paragraph{What the released code does.} We read the official
repository's \texttt{train.py}, \texttt{data\_utils.py}, \texttt{algo.py} and
\texttt{results.py} as text, without running them. Two choices matter. (a) \emph{Folds
over walk files.} \texttt{Data} collects every walk file, splits the list into control
and PD files, shuffles each list, and \texttt{separate\_fold(i)} holds out, per class,
files $[in, (i{+}1)n)$ with $n=\lfloor 0.1\cdot\#\text{files}\rfloor$; the remaining
\val{cr_em_never} files are never held out. (b) \emph{Checkpoint selection on the
held-out fold.} \texttt{train} uses a checkpoint on validation accuracy with the held-out
fold as validation data, reloads the best weights, and the same fold is scored. We
reimplemented (a) and (b) inside our reimplementation and changed nothing else, so the
file-wise arm differs from the subject-fold arm only in how folds are formed. The
released code differs from the paper's description in further details that we did not
adopt, to keep the comparison to one factor: a single training round (the learning-rate
loop returns after its first pass), early stopping on validation loss (patience 20,
minimum change 0.01) alongside the accuracy checkpoint, RMSprop, a 50-unit ELU layer per
branch with unpadded convolutions, and no input standardization.

\paragraph{Results.} With file-wise folds, \val{cr_em_share} of the tested segments come
from a subject with another walk in the training fold (\val{cr_em_share_range} over
\val{cr_em_id_nseeds} fold shuffles). A label-free RF probe on per-channel summary
statistics (mean, standard deviation, minimum and maximum of each channel) re-identifies
those segments at \val{cr_em_reid_in}, and the identity-only classifier is right on
\val{cr_em_io_in} of them and on \val{cr_em_io_out} of the segments whose subject is not
in training (\val{cr_em_io_all} overall, \val{cr_em_io_range} across shuffles). On the
in-training segments alone, $\Lambda=\val{cr_em_lam_in}$ against their \val{cr_em_maj_in}
majority rate; a $\Lambda$ that pools segments whose subject is absent from training (and
for which the lookup $m$ is undefined) is not the quantity of Prop.~\ref{prop:gap}. The
CNN reaches \val{cr_em_file_seg} segment accuracy with file-wise folds (pooled over tested
segments; the mean over folds, the unit of their \texttt{results.py}, is
\val{cr_em_file_foldmean}) against \val{em_faith_seg_ms} with subject-level folds and the
same selection rule (two seeds), a gain of \val{cr_em_gain_pts}
points, or \val{cr_em_gap_share} of the distance from subject-level folds to the published
98.7\%. A matched rerun with subject-level folds and the grouped-convolution implementation was stopped
after \val{cr_em_partial_nfolds} of its 10 folds, when the shared GPU was needed for other
work; its fold accuracies (\val{cr_em_partial_accs}) are in line with the
subject-level runs above. Under file-wise folds, the CNN's accuracy is
\val{cr_em_file_acc_in} on segments whose subject is in training and
\val{cr_em_file_acc_out} on the rest. The file-wise runs use a grouped-convolution
implementation of the same network (eighteen branches as one grouped convolution, weights
initialized by copying a network of the first implementation built under the same seed; maximum output
difference $4\times10^{-8}$ on random input).

\section{Collection site as a grouping variable}\label{app:site}
gaitpdb pools three studies, named Ga, Ju and Si in PhysioNet (Ga, $n=47$ subjects; Ju, $n=54$; Si, $n=64$), identifiable
from the record name.

\paragraph{As an identity channel.} With $s=$ site the audit gives
$\tilde\rho=\val{site_rho}$ but $\kappa=\val{site_kappa}$, equal to the majority rate
\val{site_maj}: PD is the modal label at every site, so knowing the site is worth nothing
beyond guessing, $\Lambda=\val{site_lam}$, and the audit does not fire. The median
per-feature ICC(1) by site is \val{cr_icc_site} and the label ICC by site
\val{cr_iccl_site} (Appendix~\ref{app:icc}).

\paragraph{As covariate shift.} Table~\ref{tab:site} holds out each study in turn against
a size-matched random subject split (the same number of test subjects drawn across all
sites, 20 repeats), so the contrast isolates which subjects are held out rather than how
many. The penalty is positive (the held-out site is harder) in
\val{site_nfolds_penalized} of the three folds and is dominated by \val{site_worst}
(+\val{site_worst_penalty} points); on Ju it is $-0.7$.

\begin{table}[t]
\centering\small
\caption{\textbf{Leave-one-site-out (LOSiO) on gaitpdb} (RF, subject-level).
Both protocols are subject-disjoint; they differ only in whether the held-out
subjects come from one study or from all three. The matched control draws the same
number of train/test subjects at random across sites, so the penalty is not a
training-set-size effect. Three sites means three folds, so we read this as a bounded
caution, not a headline.}
\label{tab:site}
\begin{tabular}{lcccc}
\toprule
Held-out site & $n$ subj & LOSiO & size-matched & penalty \\
\midrule
Ga & 47 & 63.8 & 75.5 $\pm$ 5.3 & +11.7 \\
Ju & 54 & 75.9 & 75.2 $\pm$ 3.7 & \ensuremath{-}0.7 \\
Si & 64 & 68.8 & 74.2 $\pm$ 5.3 & +5.5 \\
\midrule
mean & n/a & 69.5 & 75.0 & +5.5 \\
\bottomrule
\end{tabular}
\end{table}

\section{The controlled $\kappa$ sweep}\label{app:kappa}
\begin{figure*}[t]
\centering
\includegraphics[width=\textwidth]{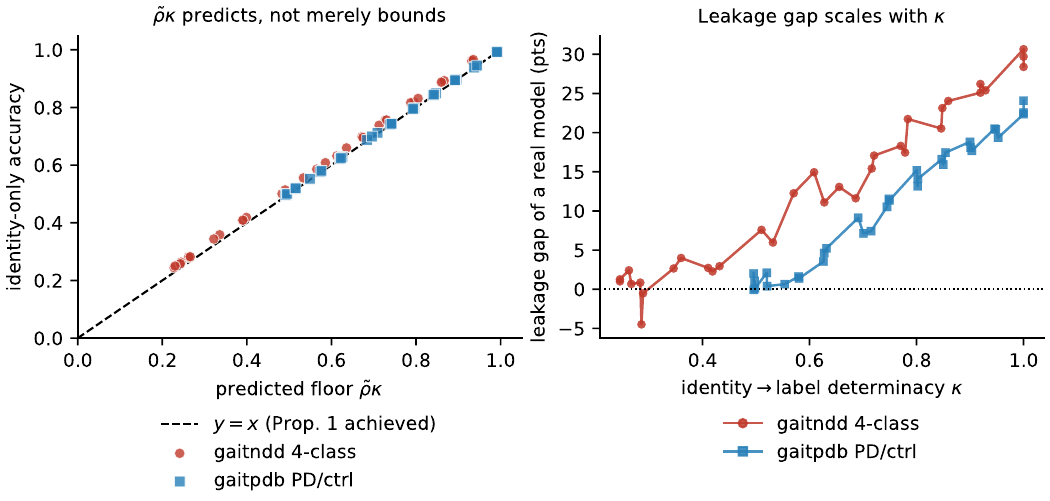}
\caption{The controlled $\kappa$ sweep. Features are never modified, so $\tilde\rho$ is
constant; only $\kappa$ varies. \textbf{Left:} identity-only accuracy against the floor
$\tilde\rho\kappa$ (near-tautological by construction). \textbf{Right:} the leakage gap
of an RF trained on the relabeled data grows with $\kappa$ and vanishes as $\kappa$
approaches chance, while subjects stay re-identifiable.}
\label{fig:kappa}
\end{figure*}

For each $q'\in\{0, 0.1,\dots,1\}$, we relabel every window independently, keeping its
subject's label with probability $q'$ and otherwise drawing a label uniformly, and repeat
three times, giving \val{ks_ndd_npts} points per dataset. Features are never modified, so
$\tilde\rho$ is constant ($\val{ks_ndd_rho}$ on gaitndd, $\val{ks_pdb_rho}$ on gaitpdb).
At each point we measure $\kappa$, the identity-only accuracy, and the record-wise minus
subject-wise gap of an RF trained on the relabeled data. Figure~\ref{fig:kappa} shows
both. The left panel is a tightness check that holds almost by construction (mean
absolute deviation from $\tilde\rho\kappa$: \val{ks_ndd_mae} points on gaitndd,
\val{ks_pdb_mae} on gaitpdb). The right panel is the result: the RF's gap correlates with
$\kappa$ at $r=\val{ks_ndd_corrkg}$ on gaitndd and $r=\val{ks_pdb_corrkg}$ on gaitpdb.
The two controls of \S\ref{sec:kappa} (site grouping and HAR) vary $\kappa$ with the task
intact.

\section{The permutation baseline}\label{app:perm}
We implement the identity-confounding permutation test of \citet{chaibubneto2019} under
the record-wise protocol whose accuracy is in question (RF, 5-fold, label-stratified),
refitting the model on each permuted label vector.
\begin{itemize}\itemsep1pt
\item \textbf{Unrestricted null.} Shuffle $y$ across all windows. This destroys both the
disease signal and the identity-to-label map, so the null sits at chance.
\item \textbf{Restricted null.} Permute the diagnosis among subjects, then give every
window of a subject its new label. $\kappa$ is preserved and identity stays recoverable;
only the association between signal and diagnosis is destroyed.
\end{itemize}
The one-sided $p$ is the share of null accuracies at or above the observed accuracy, with
the $+1$ correction. Table~\ref{tab:perm} reports both nulls: 200 permutations for the
gait tasks and 100 for EEG and voice (same code).

The unrestricted test calls every leaked score significant. The restricted test is not
significant on either gait task (on gaitpdb the null, \val{perm_pdb_re_null}, exceeds the
observed \val{perm_pdb_obs}), in agreement with $\Lambda$. On voice it is borderline
($p=\val{cr_perm_voice_re_pfrac}$ with 5-fold record-wise CV, as in Table~\ref{tab:perm};
with the 3-fold CV that every other voice analysis uses, \val{cr_perm_voice3_obs} against a
null of \val{cr_perm_voice3_re_null}, $p=\val{cr_perm_voice3_re_p}$) while the interval for
$\Lambda$ crosses zero. On EEG it is
significant while $\Lambda>0$. The tests answer different questions. The restricted test
asks whether one trained model beats what that model extracts from identity under
permuted labels; the EEG RF does (it learned some disease signal, \val{eeg_besthon}
subject-disjoint against a \val{eeg_maj} baseline). $\Lambda$ asks whether the protocol
admits a winner without the task; on EEG it does (identity-only \val{eeg_idonly}). A
model that uses identity weakly therefore passes the restricted test while its
record-wise score remains inflated (\val{eeg_bestrec} record-wise against
\val{eeg_besthon} subject-disjoint). The test also costs one cross-validated refit per
permutation; $\Lambda$ needs none of the target model.

\begin{table*}[t]
\centering
\small
\setlength{\tabcolsep}{4pt}
\caption{\textbf{Permutation tests of \citet{chaibubneto2019}} under the record-wise protocol (RF, 5-fold). The unrestricted null shuffles labels across windows; the restricted null permutes the diagnosis among subjects. Gait: 200 permutations; voice and EEG: 100 permutations with the same code. Accuracies are record-wise, window-level (\%); Observed is the score of the permutation run itself (one 5-fold run), so it can differ slightly from Table~\ref{tab:leakage}. The restricted test and $\Lambda$ agree on gait; on voice the test is borderline and the $\Lambda$ interval crosses zero; they disagree on EEG, where the test is significant and $\Lambda>0$ (Appendix~\ref{app:perm}).}
\label{tab:perm}
\begin{tabular}{lcccccc}
\toprule
 & & \multicolumn{2}{c}{Unrestricted} & \multicolumn{2}{c}{Restricted} & \\
\cmidrule(lr){3-4}\cmidrule(lr){5-6}
Task & Observed & null & $p$ & null & $p$ & perms \\
\midrule
gaitndd 4-class & 92.1 & 28.8 & $<$0.005 & 91.3 & 0.224 & 200 \\
gaitpdb PD/ctrl & 98.5 & 53.7 & $<$0.005 & 99.3 & 1.000 & 200 \\
PD voice & 91.8 & 72.3 & $<$0.010 & 86.9 & 0.050 & 100 \\
UCI EEG & 83.1 & 60.7 & $<$0.010 & 77.3 & $<$0.010 & 100 \\
\bottomrule
\end{tabular}
\end{table*}

\section{Preprocessing of the UCI EEG data}\label{app:eeg}
The corpus has 122 subjects (77 alcoholic, 45 control) with 64-channel scalp EEG at
\SI{256}{\hertz}; each trial is one second recorded during a visual object-recognition
task. We take up to 25 trials per subject, the same cap for every subject, and discard
truncated or malformed trials. Every EEG result in this paper uses the cached feature
file of our original run, which holds \val{eeg_nwin} trials from \val{eeg_nsubj}
subjects: the archives of seven subjects (the \texttt{co3} series, six alcoholic and one
control) are absent from it. Rebuilding the features from all 122 archives (\val{cr_eeg122_ntr} trials) changes no
conclusion: the RF probe gives $\tilde\rho=\val{cr_eeg122_rho}$ and $\Lambda=\val{cr_eeg122_lam}$,
the identity-only classifier \val{cr_eeg122_io}, the RF \val{cr_eeg122_rfrec} record-wise
against \val{cr_eeg122_rfsub} subject-wise, and the restricted permutation test is again
significant (\val{cr_eeg122_pobs} against a null of \val{cr_eeg122_pnull},
$p=\val{cr_eeg122_pp}$). Features are the generic
per-channel statistics used for gait: mean, standard deviation, skewness, kurtosis,
peak-to-peak range, lag-1 autocorrelation and the relative power in five bands (delta,
theta, alpha, beta, gamma) from a Welch periodogram, 704 features per trial. Undefined
skewness and kurtosis on a dead channel are set to zero.

\section{The 1D-CNN on raw signal}\label{app:cnn}
Three 1D convolution blocks (32, 64, 64 channels; kernels 5, 5, 3; batch norm; ReLU;
max-pooling after the first two), global average pooling, dropout 0.3 and a linear
classifier, trained from scratch on each training fold with Adam ($10^{-3}$, weight
decay $10^{-4}$), batch 64, for 60 epochs on gaitndd and 25 on gaitpdb, on raw windows
standardized with training-fold statistics (gaitpdb decimated to \SI{50}{\hertz}). Both
protocols use the same network, schedule and seed.

\begin{table*}[t]
\setlength{\tabcolsep}{5pt}
\centering
\small
\caption{The leakage gap is not an artifact of hand-crafted features. A 1D-CNN trained end-to-end on the \emph{raw} multichannel signal shows the same large gap, and its subject-disjoint accuracy is no better than the shallow models'. We do not observe a monotone capacity--gap relation: on gaitndd 4-class the CNN's gap is \emph{smaller} than the random forest's. Best shallow $\Delta$ is the largest gap over the five feature-based models.}
\label{tab:cnn}
\begin{tabular}{lcccc}
\toprule
Task & CNN rec. & CNN subj. & CNN $\Delta$ & Best shallow $\Delta$ \\
\midrule
gaitndd 4-class & 87.0 & 59.3 & 27.6 & 29.0 \\
gaitndd ctrl/dis. & 94.4 & 79.8 & 14.6 & 11.3 \\
gaitpdb PD/ctrl & 99.2 & 71.7 & 27.5 & 25.9 \\
\bottomrule
\end{tabular}
\end{table*}

\begin{figure*}[t]
\centering
\includegraphics[width=\textwidth]{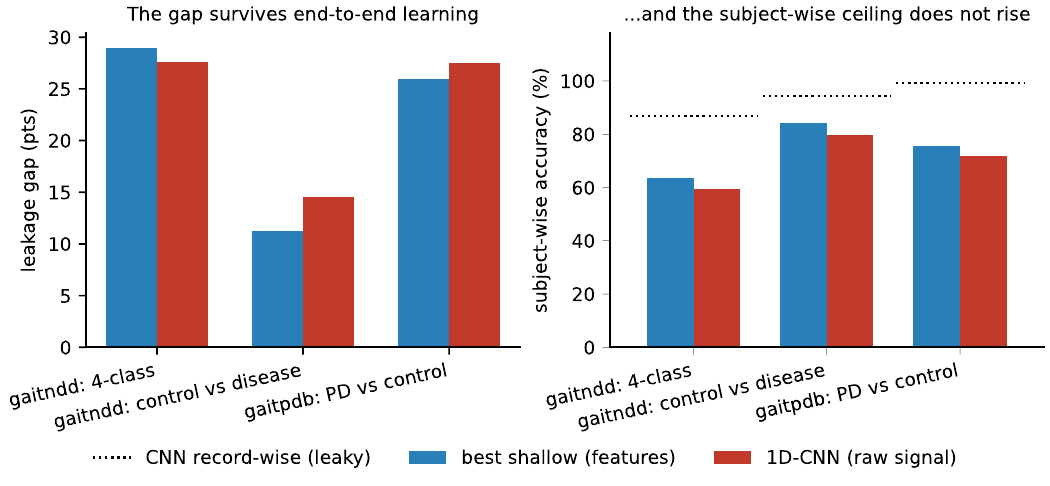}
\caption{Left: the leakage gap survives end-to-end learning on the raw signal. Right: the
subject-wise ceiling does not rise, so neither the gap nor the modest subject-wise
performance is an artifact of hand-crafted features.}
\label{fig:cnn}
\end{figure*}

\section{Per-subject normalization}\label{app:mitigation}
We compare raw features with per-subject $z$-scored features (each subject standardized
with that subject's own windows, which uses no labels and is available at deployment) on
$\rho$, the ILI, the identity-only accuracy and the gap of task-trained models. On gaitndd,
$z$-scoring removes the between-subject component of each feature, such as a person's
typical stride interval and its variability, and that is where the disease signal lies:
removing what makes a person recognizable also removes what makes them diagnosable.

\begin{table*}[t]
\setlength{\tabcolsep}{5pt}
\centering
\small
\caption{Removing identity by preprocessing rather than fixing the split? Per-subject $z$-scoring (each subject standardized against their own windows, which is legitimate at deployment) suppresses identity to different degrees, but never yields a trustworthy record-wise estimate: on gaitndd it removes identity only by destroying the disease information (subject-wise accuracy falls to the majority baseline); on gaitpdb it removes little identity; on voice it removes identity, but there was little subject-wise performance above the \val{maj_voice} majority baseline to preserve. Subj-wise = best window-level subject-disjoint accuracy; Gap $\Delta$ is the RF's. Raw rows come from this experiment's own runs, so they can differ slightly from Tables~\ref{tab:leakage} and~\ref{tab:crossdomain}. Below-chance ILI values (sampling noise) are clamped to $0$.}
\label{tab:mitigation}
\begin{tabular}{llccccc}
\toprule
Dataset & Features & $\rho$ & ILI & Identity-only & Subj-wise & Gap $\Delta$ \\
\midrule
gaitndd 4-cls & raw & 0.933 & 0.95 & 96.1 & 63.7 & +29.0 \\
 & per-subj.\ $z$ & 0.207 & 0.18 & 40.8 & 32.6 & +10.7 \\
\midrule
gaitpdb & raw & 0.992 & 1.00 & 99.3 & 75.7 & +22.8 \\
 & per-subj.\ $z$ & 0.812 & 0.84 & 92.0 & 64.6 & +15.4 \\
\midrule
PD voice & raw & 0.856 & 0.83 & 96.4 & 79.2 & +9.8 \\
 & per-subj.\ $z$ & 0.021 & 0.00 & 65.6 & 75.5 & \ensuremath{-}0.2 \\
\bottomrule
\end{tabular}
\end{table*}

\section{Inflation and windows per subject}\label{app:dose}
\begin{figure*}[t]
\centering
\includegraphics[width=\textwidth]{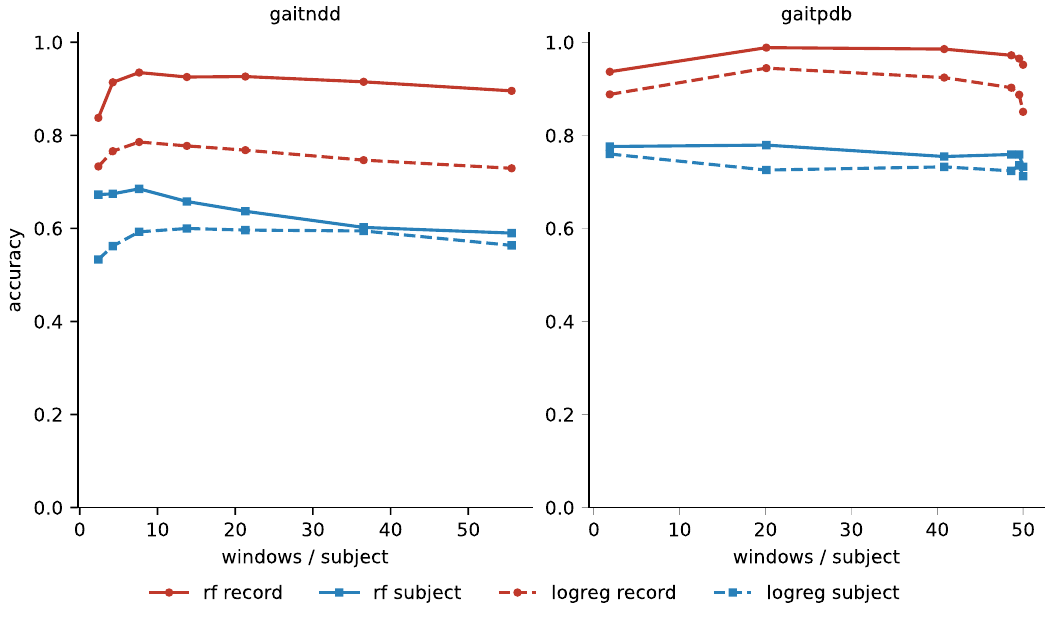}
\caption{Accuracy versus windows per subject. Record-wise accuracy (red) stays high;
subject-wise accuracy (blue) is flat or declines.}
\label{fig:dose}
\end{figure*}

As windows shorten and the number of windows per subject $n_s$ grows, the record-wise
score stays high while the subject-wise score is flat or declines, so the gap widens
(Figure~\ref{fig:dose}). More windows give a leaky split more chances to match a test
window to the same subject in training.

\section{Sensor requirements of leakage-free screening}\label{app:frugal}
\begin{figure}[t]
\centering
\includegraphics[width=\linewidth]{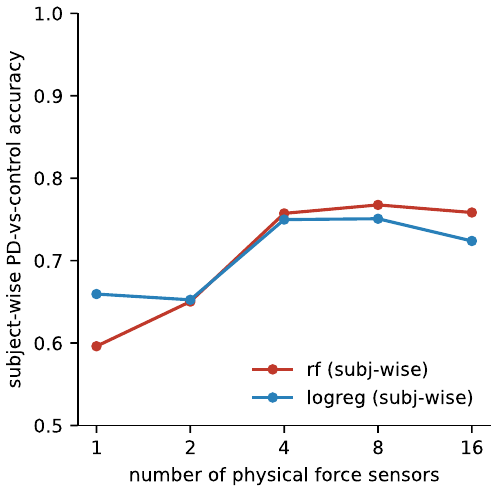}
\caption{Subject-wise PD-vs-control accuracy versus number of force sensors.}
\label{fig:frugal}
\end{figure}

Table~\ref{tab:frugal} and Figure~\ref{fig:frugal} show subject-wise PD-vs-control
accuracy as the gaitpdb sensor set shrinks. A four-sensor layout (two per foot) matches
the full array (\val{frug_four} vs.\ \val{frug_all}). With two sensors, accuracy falls to
\val{frug_two}, and with a single forefoot sensor to \val{frug_one}, near the
\val{maj_pdb} majority rate.

\begin{table}[ht]
\centering
\small
\setlength{\tabcolsep}{4pt}
\caption{Subject-disjoint (subject-wise) gaitpdb PD-vs-control accuracy as physical force sensors are removed. Most of the accuracy survives drastic reduction. Values come from this experiment's own runs, so the full-array row can differ slightly from Table~\ref{tab:leakage}.}
\label{tab:frugal}
\begin{tabular}{lcccc}
\toprule
Sensor set & \#Sens. & RF acc. & RF AUC & LR acc. \\
\midrule
\texttt{all16+totals} & 16 & 75.8\% & 0.84 & 72.4\% \\
\texttt{all16} & 16 & 75.9\% & 0.84 & 73.1\% \\
\texttt{4perfoot} & 8 & 76.8\% & 0.84 & 75.1\% \\
\texttt{2perfoot} & 4 & 75.7\% & 0.84 & 75.0\% \\
\texttt{totals\_only} & 2 & 63.0\% & 0.67 & 60.3\% \\
\texttt{1perfoot} & 2 & 65.0\% & 0.72 & 65.2\% \\
\texttt{1sensor} & 1 & 59.6\% & 0.65 & 65.9\% \\
\bottomrule
\end{tabular}
\end{table}

\section{Probe sweep, subject bootstrap and error decomposition}\label{app:probes}
For every task we run ten probes under the subject-stratified record-wise CV of
Table~\ref{tab:oracle} (same folds): $k$-NN with $k\in\{1,5,25\}$, logistic regression
with $C\in\{0.01,1,100\}$, RF (200 trees) with depth 3, depth 10 and unlimited depth, and
the MLP of our model set (two hidden layers, early stopping on 10\% of the training fold).
Table~\ref{tab:probes} reports $\tilde\rho$ and $\Lambda$ per probe. A fit is flagged
degenerate when its re-identification accuracy on its own training fold is below 0.5.
Three fits are degenerate: $k$-NN with $k=25$ on voice ($k$ exceeds the four or so
training recordings per speaker), the MLP on voice (training re-identification
\val{cr_train_voice_mlp}), and the depth-3 RF on HAR. A degenerate fit can only lower
$\tilde\rho$, so it can hide an alarm but cannot raise one. The bootstrap of Appendix~\ref{app:methods} gives each probe an
interval; for the audit statistic, the max over all ten probes is taken again inside each
resample (Table~\ref{tab:boot}), so the interval includes the probe selection.

\begin{table*}[t]
\centering
\small
\setlength{\tabcolsep}{3.5pt}
\caption{\textbf{Ten probes per task.} $\tilde\rho$ / $\Lambda$ for each probe under the same subject-stratified record-wise folds as Table~\ref{tab:oracle}. $\Lambda$ in bold: its subject-bootstrap 95\% interval lies above $0$. $^\ast$Degenerate fit (re-identification accuracy on its own training fold below 0.5). The last rows count probes with $\Lambda>0$ (point estimate) and with the interval above $0$.}
\label{tab:probes}
\begin{tabular}{lcccccc}
\toprule
Probe & gaitndd 4-class & gaitndd ctrl/dis. & gaitpdb PD/ctrl & PD voice & UCI EEG & UCI-HAR \\
\midrule
$k$-NN, $k{=}1$ & 0.70 / \textbf{+0.38} & 0.70 / \ensuremath{-}0.03 & 0.99 / \textbf{+0.41} & 0.81 / +0.06 & 0.51 / \ensuremath{-}0.11 & 0.75 / \ensuremath{-}0.06 \\
$k$-NN, $k{=}5$ & 0.58 / \textbf{+0.25} & 0.58 / \ensuremath{-}0.15 & 0.99 / \textbf{+0.41} & 0.74 / \ensuremath{-}0.02 & 0.49 / \ensuremath{-}0.12 & 0.65 / \ensuremath{-}0.08 \\
$k$-NN, $k{=}25$ & 0.52 / \textbf{+0.19} & 0.52 / \ensuremath{-}0.21 & 0.97 / \textbf{+0.39} & 0.37$^\ast$ / \ensuremath{-}0.38 & 0.50 / \ensuremath{-}0.11 & 0.60 / \ensuremath{-}0.09 \\
LR, $C{=}0.01$ & 0.60 / \textbf{+0.27} & 0.60 / \ensuremath{-}0.13 & 0.99 / \textbf{+0.41} & 0.45 / \ensuremath{-}0.30 & 0.84 / \textbf{+0.22} & 0.58 / \ensuremath{-}0.09 \\
LR, $C{=}1$ & 0.79 / \textbf{+0.46} & 0.79 / +0.06 & 0.99 / \textbf{+0.41} & 0.81 / +0.06 & 0.88 / \textbf{+0.27} & 0.63 / \ensuremath{-}0.08 \\
LR, $C{=}100$ & 0.76 / \textbf{+0.43} & 0.76 / +0.03 & 0.99 / \textbf{+0.41} & 0.80 / +0.05 & 0.83 / \textbf{+0.21} & 0.59 / \ensuremath{-}0.09 \\
RF, depth 3 & 0.55 / \textbf{+0.22} & 0.55 / \ensuremath{-}0.18 & 0.56 / \ensuremath{-}0.02 & 0.74 / \ensuremath{-}0.01 & 0.42 / \ensuremath{-}0.19 & 0.25$^\ast$ / \ensuremath{-}0.15 \\
RF, depth 10 & 0.90 / \textbf{+0.58} & 0.90 / \textbf{+0.17} & 0.95 / \textbf{+0.37} & 0.84 / +0.08 & 0.74 / \textbf{+0.12} & 0.73 / \ensuremath{-}0.06 \\
RF, full depth & 0.93 / \textbf{+0.61} & 0.93 / \textbf{+0.20} & 0.99 / \textbf{+0.41} & 0.86 / +0.10 & 0.85 / \textbf{+0.24} & 0.89 / \ensuremath{-}0.04 \\
MLP & 0.80 / \textbf{+0.48} & 0.80 / +0.07 & 0.99 / \textbf{+0.41} & 0.05$^\ast$ / \ensuremath{-}0.70 & 0.75 / \textbf{+0.13} & 0.69 / \ensuremath{-}0.07 \\
\midrule
$\Lambda>0$ (point) & 10/10 & 5/10 & 9/10 & 5/10 & 6/10 & 0/10 \\
interval above 0 & 10/10 & 2/10 & 9/10 & 0/10 & 6/10 & 0/10 \\
\bottomrule
\end{tabular}
\end{table*}
\begin{table}[t]
\centering
\small
\setlength{\tabcolsep}{3pt}
\caption{Subject-level bootstrap of $\Lambda$ (2,000 resamples, no refits). RF: the single probe of Table~\ref{tab:oracle}. Nested max: the best of the ten probes, chosen again inside every resample.}
\label{tab:boot}
\begin{tabular}{lcccc}
\toprule
Task & RF 95\% CI & $P_{>0}$ & Nested-max CI & $P_{>0}$ \\
\midrule
gaitndd 4-class & [+0.48, +0.66] & 1.00 & [+0.48, +0.66] & 1.00 \\
gaitndd ctrl/dis. & [+0.09, +0.32] & 1.00 & [+0.09, +0.32] & 1.00 \\
gaitpdb PD/ctrl & [+0.34, +0.48] & 1.00 & [+0.34, +0.48] & 1.00 \\
PD voice & [\ensuremath{-}0.06, +0.28] & 0.88 & [\ensuremath{-}0.06, +0.28] & 0.88 \\
UCI EEG & [+0.15, +0.32] & 1.00 & [+0.18, +0.35] & 1.00 \\
UCI-HAR & [\ensuremath{-}0.05, \ensuremath{-}0.02] & 0.00 & [\ensuremath{-}0.05, \ensuremath{-}0.02] & 0.00 \\
\bottomrule
\end{tabular}
\end{table}

\paragraph{Error decomposition.} At $\kappa=1$, every test record carries its subject's
modal label, so the identity-only classifier is right on every correctly re-identified
record and on a share $q$ of the misidentified ones: its accuracy is exactly
$\rho+(1-\rho)q$ with $\rho$ pooled over records. Table~\ref{tab:decomp} reports $q$; on EEG and voice it
sits near the majority rate, which is what a misidentification to a random other subject
would give. This explains why the classifier exceeds $\tilde\rho\kappa$ by 9 to 11 points
on EEG and voice but not on gait, where $\rho\approx1$.

\begin{table}[t]
\centering
\small
\setlength{\tabcolsep}{4pt}
\caption{Error decomposition of the identity-only classifier (RF probe, records pooled over folds). $q$: share of misidentified records that still receive their own label. At $\kappa=1$, accuracy $=\rho+(1-\rho)q$ exactly.}
\label{tab:decomp}
\begin{tabular}{lccccc}
\toprule
Task & $\rho$ & $q$ & $\rho+(1-\rho)q$ & Id-only & $\pi_{\max}$ \\
\midrule
gaitndd 4-class & 0.933 & 0.42 & 0.961 & 0.961 & 0.326 \\
gaitndd ctrl/dis. & 0.933 & 0.68 & 0.979 & 0.979 & 0.729 \\
gaitpdb PD/ctrl & 0.992 & 0.11 & 0.993 & 0.993 & 0.580 \\
PD voice & 0.856 & 0.75 & 0.964 & 0.964 & 0.754 \\
UCI EEG & 0.854 & 0.63 & 0.946 & 0.946 & 0.617 \\
\bottomrule
\end{tabular}
\end{table}

\section{Variance components: per-feature ICC}\label{app:icc}
Table~\ref{tab:icc} reports the one-way random-effects ICC(1) of every feature, grouped
by subject (unbalanced form with $k_0=(N-\sum_s n_s^2/N)/(|\mathcal{S}|-1)$), its median
over features, and the label ICC (mean ICC(1) of the one-vs-rest class indicators).
Per-feature ICC understates what a classifier on the joint feature vector recovers.
HAR has a median feature ICC of \val{cr_icc_har}, yet the RF probe re-identifies its
subjects at \val{rho_har}; EEG has \val{cr_icc_eeg} and \val{rho_eegalc}. Part of HAR's
low ICC is activity-driven variance, but within a single activity the median is still
only \val{cr_icc_harwithin} (median over the six activities). Identity is spread across
many features, none of which carries it alone,
and $\tilde\rho$ is in accuracy units, so $\tilde\rho\kappa$ can be set against a
reported accuracy.

\begin{table}[t]
\centering
\small
\setlength{\tabcolsep}{4pt}
\caption{Per-feature ICC(1) by subject (median over features) against the RF probe's re-identification accuracy $\rho$ and the label ICC.}
\label{tab:icc}
\begin{tabular}{lccc}
\toprule
Dataset (group) & median ICC(1) & $\rho$ (RF) & label ICC \\
\midrule
gaitndd (subject) & 0.81 & 0.933 & 1.000 \\
gaitpdb (subject) & 0.85 & 0.992 & 1.000 \\
PD voice (subject) & 0.75 & 0.856 & 1.000 \\
UCI EEG (subject) & 0.28 & 0.854 & 1.000 \\
UCI-HAR (subject) & 0.04 & 0.896 & 0.000 \\
gaitpdb (site) & 0.02 & n/a & 0.005 \\
UCI-HAR, within activity & 0.28 & n/a & n/a \\
\bottomrule
\end{tabular}
\end{table}

\end{document}